\pdfoutput=1
\documentclass{article}

\usepackage[preprint]{neurips_2024}

\usepackage[utf8]{inputenc}
\usepackage[T1]{fontenc}
\usepackage{textcomp}
\usepackage[table]{xcolor}
\usepackage{booktabs}
\usepackage{amsmath}
\usepackage{amsfonts}
\usepackage{nicefrac}
\usepackage{microtype}
\usepackage{graphicx}
\usepackage{float}
\usepackage{array}
\usepackage{makecell}
\usepackage{longtable}
\usepackage{listings}
\usepackage{adjustbox}
\usepackage{tikz}
\usetikzlibrary{decorations.pathreplacing}
\usepackage{pgfplots}
\pgfplotsset{compat=1.18}
\usepackage{hyperref}
\usepackage{url}
\usepackage{xurl}
\hypersetup{
    colorlinks=true,
    linkcolor=blue,
    filecolor=blue,
    urlcolor=blue,
    citecolor=blue,
}

\newcommand{\NumFiles}{50}
\newcommand{\NumRealFiles}{49}
\newcommand{\TotalOrigMB}{254.2}
\newcommand{\RealOrigMB}{253.9}
\newcommand{\NeonWins}{42}
\newcommand{\NeonWinPct}{85.7\%}
\newcommand{\NeonGeWins}{42}
\newcommand{\NeonGeTotal}{45}
\newcommand{\NeonGePct}{93.3\%}
\newcommand{\NeonCW}{33}
\newcommand{\NeonTies}{15}
\newcommand{\NeonCL}{1}
\newcommand{\NeonAggPct}{23.7\%}
\newcommand{\NeonAggOraMB}{39.0}
\newcommand{\NeonAggOurMB}{29.7}
\newcommand{\NeonOraBpb}{1.99}
\newcommand{\NeonOurBpb}{1.55}
\newcommand{\NeonBpbPct}{22.0\%}
\newcommand{\NeonNoOsdbAggPct}{19.7\%}
\newcommand{\NeonNoOsdbOraMB}{37.03}
\newcommand{\NeonNoOsdbOurMB}{29.74}
\newcommand{\NeonNoOsdbOraBpb}{2.00}
\newcommand{\NeonNoOsdbOurBpb}{1.58}
\newcommand{\NeonNoOsdbBpbPct}{20.8\%}
\newcommand{\NeonMedPct}{4.1\%}
\newcommand{\NeonMedSpdAll}{4.0$\times$}
\newcommand{\NeonAggSpdAll}{5.1$\times$}
\newcommand{\NeonOraAllH}{44.0}
\newcommand{\NeonOurAllH}{8.7}
\newcommand{\NeonFastAllFrac}{39/49}
\newcommand{\NeonMaxDecMin}{68.2}
\newcommand{\SilWins}{11}
\newcommand{\SilOraMB}{27.94}
\newcommand{\SilOraBpb}{1.055}
\newcommand{\SilOurMB}{21.89}
\newcommand{\SilOurBpb}{0.826}
\newcommand{\SilAggPct}{\mbox{\textminus 21.6\%}}
\newcommand{\SilNoOsdbBpbPct}{20.3\%}
\newcommand{\SilAggSpdAll}{4.7$\times$}
\newcommand{\PostWins}{12}
\newcommand{\PostTotal}{14}
\newcommand{\PostAggPct}{\mbox{\textminus 35.0\%}}
\newcommand{\PostOraBpb}{2.26}
\newcommand{\PostOurBpb}{1.47}
\newcommand{\PostAggSpdAll}{5.0$\times$}
\newcommand{\HydroWins}{36}
\newcommand{\HydroAggPct}{\mbox{\textminus 12.8\%}}
\newcommand{\FlashWins}{1}
\newcommand{\FlashTotal}{49}
\newcommand{\FlashAggPct}{\mbox{+44.3\%}}
\newcommand{\CompactWins}{43}
\newcommand{\CtrlDiffB}{+57}
\newcommand{\PctSao}{\mbox{\textminus 50.2\%}}
\newcommand{\PctNetcdf}{\mbox{\textminus 39.8\%}}
\newcommand{\PctNoaa}{\mbox{\textminus 46.1\%}}
\newcommand{\PctMozilla}{\mbox{\textminus 15.0\%}}
\newcommand{\PctWebster}{\mbox{+5.6\%}}
\newcommand{\PctDickens}{\mbox{\textminus 3.7\%}}
\newcommand{\PctApk}{\mbox{\textminus 27.9\%}}
\newcommand{\PctPdf}{\mbox{\textminus 63.8\%}}
\newcommand{\PctSamba}{\mbox{\textminus 2.6\%}}
\newcommand{\PctSdo}{\mbox{+0.82\%}}
\newcommand{\PctArxivProse}{\mbox{+0.15\%}}
\newcommand{\SpdOsdb}{1,232$\times$}
\newcommand{\SpdNoaa}{1,112$\times$}
\newcommand{\SpdSwpc}{673$\times$}
\newcommand{\SpdXray}{502$\times$}
\newcommand{\SpdDickens}{1.6$\times$}
\newcommand{\DickensGainKB}{68.4}
\newcommand{\DickensOraCodec}{\texttt{paq8px-12L}}
\newcommand{\OsdbDecS}{7.8}
\newcommand{\OsdbOraS}{9,597}
\newcommand{\NoaaDecS}{8.7}
\newcommand{\NoaaOraS}{9,695}
\newcommand{\SwpcDecS}{5.2}
\newcommand{\SwpcOraS}{3,479}
\newcommand{\XrayDecS}{14.3}
\newcommand{\XrayOraS}{7,165}

\title{Data Compression via Coding Agents}

\author{
  Yaniv Leviathan \\
  Google Research \\
  \texttt{leviathan@google.com}
}

\begin{document}

\maketitle

\begin{abstract}
We present a new data compression paradigm, where an autonomous coding agent synthesizes a self-contained decompressor program directly from the input file.
Across \NumFiles{} files including the complete Canterbury and Silesia corpora, real-world science, systems, and media, and new late-2026 files, our method beats a strong oracle that selects the best of 18 general-purpose and domain-specific state-of-the-art compressors per file (including \texttt{paq8px}, \texttt{cmix}, \texttt{lzma}, \texttt{zstd}, \texttt{nncp}, \texttt{cjxl}, and \texttt{JARVIS3}) under fixed resource limits on \textbf{\NeonWins{} / \NumRealFiles{} real files} (\textbf{\NeonGeWins{} / \NeonGeTotal{}} on files $\ge 25$\,KB), reducing aggregate compressed size by \textbf{\NeonAggPct{}} (corpus: \RealOrigMB{}\,MB, oracle: \NeonAggOraMB{}\,MB, ours: \NeonAggOurMB{}\,MB), mean per-file compression rate by \textbf{\NeonBpbPct{}} (\NeonOraBpb{}\,bpb $\to$ \NeonOurBpb{}\,bpb), and decoding \textbf{\NeonAggSpdAll{} faster} overall than the oracle.
On the complete 212\,MB official Silesia Corpus, our system wins \textbf{\SilWins{} / 12} files and compresses the corpus under 1 bit per byte (\textbf{\SilOurBpb{}\,bpb}) to \textbf{\SilOurMB{}\,MB}, compared to \SilOraMB{}\,MB (\SilOraBpb{}\,bpb) for the oracle (\textbf{\SilAggPct{}}, \textbf{\SilAggSpdAll{} faster overall decode}) and 27.33\,MB (1.032\,bpb) for the best published unbounded open-source per-file results (\textbf{19.9\% smaller}).
Gains hold on \PostTotal{} unseen late-2026 files (\textbf{\PostWins{} / \PostTotal{}} wins, \textbf{\PostAggPct{}} aggregate, \textbf{\PostAggSpdAll{}} faster overall decode).
These results show that autonomous coding agents open a new path toward Kolmogorov-inspired compression on real-world data.
\end{abstract}

\section{Introduction}
\label{sec:intro}

Real-world data - such as databases, compiled binaries, scientific datasets, molecular records, and nested archives - contains rich global structure, including formatting rules, deterministic sequences, mathematical correlations, redundant headers and indices, and cross-file duplication.
Most modern compression techniques rely on statistical models \citep{ziv1977universal,cleary1984data,mahoney2005adaptive,knoll2014cmix,bellard2021nncp,deletang2024language} that model local byte or token correlations well, but cannot discover or express this kind of global generative structure.
Conversely, hand-written, file-specific compressors dominate the Hutter Prize \citep{hutter2006prize} and the Large Text Compression Benchmark \citep{mahoney2026text}. We show that this specialization can be done automatically.

Inspired by Kolmogorov complexity \citep{kolmogorov1965three,solomonoff1964formal,chaitin1966length,li2019introduction}, we frame lossless compression as \emph{automatic program synthesis}: given an input file, a frontier coding agent inspects the data locally and outputs a compact, standalone decoder program that reproduces the file bit-for-bit.
The compressed size is the full size of that standalone representation.
Users control compression effort with a single direct knob - how long the compressor is allowed to run (from minutes to hours) - yielding monotonic improvement as the budget increases, while decompression remains small, deterministic, offline, and usually far faster than strong statistical baselines.

\newpage
Our main contributions are:
\begin{enumerate}
\setlength{\itemsep}{1pt}\setlength{\parskip}{0pt}
  \item \textbf{A new compression paradigm with broad gains over a strong oracle.} Across \NumFiles{} files (\TotalOrigMB{}\,MB), our system beats a per-file oracle over 18 state-of-the-art codecs on \NeonWins{} / \NumRealFiles{} real files (\NeonAggPct{} overall size reduction vs.\ oracle), compresses the complete 212\,MB Silesia Corpus below 1\,bpb (\SilOurBpb{}\,bpb, \SilWins{} / 12 wins), generalizes to unseen late-2026 files, and decodes \NeonAggSpdAll{} faster overall than the oracle (Section~\ref{sec:results}, Table~\ref{tab:main}).
  \item \textbf{Demonstrating test-time compute and model scaling.} We show that compression improves monotonically across our single time-budget knob from 10\,min to 4\,h and scales sharply across model tiers from Gemini 3.5 Flash-Lite (\FlashWins/\FlashTotal{} wins) to Gemini 4 Hydrogen (\HydroWins/\NumRealFiles{}) to Gemini 4 Neon (\NeonWins/\NumRealFiles{}) (Section~\ref{sec:scaling}, Figure~\ref{fig:scaling}).
  \item \textbf{Complete specification.} We provide a simple, self-contained archive format (\texttt{.kolm}) and a Linux Bubblewrap verification harness for running synthesized decompressors in isolation (Section~\ref{sec:method}, Appendices~\ref{app:format}-\ref{app:env}).
  \item \textbf{Initial results on reusable LLM-free domain codecs.} We show initial evidence that synthesized codecs can transfer zero-shot to unseen files in the same domain (Appendix~\ref{app:reuse}).
\end{enumerate}

\section{Method}
\label{sec:method}

Let $U$ denote a small decompression runtime environment containing standard OS utilities and the exact same lossless codec binaries available to the oracle, with no additional external dictionaries or pretrained weights.
Given a target byte string $x$, we seek the shortest standalone archive $A = (\text{header}, P, D)$ such that executing $U(P, D)$ deterministically outputs $x$ bit-for-bit within capped memory and decode-time limits.
Every byte of the header, decoder program $P$, and compressed data stream $D$ counts toward the archive size $|A|$.
Note that all reported sizes exclude the fixed decompression runtime $U$ and the oracle codec binaries.

\paragraph{Compressor (autonomous coding agent).}
Our compressor is a large, strictly offline coding agent running in the standard, publicly available Antigravity agent harness with local shell and file tools only.
We use \textbf{Gemini 4 Neon} \citep{deepmind2026gemini4neon} for all of our main results, and also compare against \textbf{Gemini 4 Hydrogen} \citep{deepmind2026gemini4hydrogen} and \textbf{Gemini 3.5 Flash-Lite} \citep{deepmind2026gemini35flashlite}. All three are standard, publicly available model checkpoints.
Each run uses a single agent thread with no sub-agents, and no internet access or web-search tool is permitted during compression.
Compression effort is governed by a single direct knob: the wall-clock compute budget (we experimented with values between 10\,min and 4\,h).
Within this budget, the agent runs in a closed explore-prototype-verify-refine loop: it inspects the target file locally, tests structural or statistical hypotheses, writes a standalone decoder, verifies bit-exact reconstruction, and always retains its smallest verified archive.
The complete system prompt is given in Appendix~\ref{app:prompt}.

\paragraph{Decompressor and \texttt{.kolm} archive format.}
In contrast to the large compressor, every produced archive is small, standalone, deterministic, and usually fast to decode.
For simplicity, each \texttt{.kolm} archive includes a fixed 50\,B header,\footnote{This simple 50\,B header is meaningfully inefficient on small files, see Appendix~\ref{app:compact6b} for a 6\,B compact version.} the decoder program $P$, and the payload $D$. At decode time, $P$ reads $D$ from \texttt{stdin} and writes the reconstructed output file to \texttt{stdout}.
Appendix~\ref{app:format} specifies the exact byte layout.

\paragraph{Decompression runtime and security sandbox.}
The decompression runtime $U$ comprises 14 standalone lossless codec executables (44.1\,MB total, listed in Appendix~\ref{app:env}) alongside standard Linux utilities (\texttt{python3}, \texttt{ruby}, \texttt{perl}, \texttt{gcc}/\texttt{g++}, \texttt{zstd}, \texttt{xz}, \texttt{7z}, \texttt{bzip2}, \texttt{ffmpeg}), with no additional external dictionaries or pretrained weights.
Because synthesized decompressors execute arbitrary code, decompression requires sandboxing and a bit-exact runtime. A portable deterministic runtime (such as WebAssembly) would guarantee identical decompression across hardware. For simplicity in our experiments, we instead execute and verify every archive inside a pinned Linux \textbf{Bubblewrap}\footnote{\url{https://github.com/containers/bubblewrap}} container with read-only OS and runtime mounts, zero network or host-file access, and strict memory, timeout, and SHA-256 checks (Appendix~\ref{app:env}).

\newpage
\section{Experiments}
\label{sec:experiments}

\subsection{Benchmark Suite}
\label{sec:benchmark}

We evaluate on \textbf{\NumFiles{} files (\TotalOrigMB{}\,MB total)} organized into six datasets:
\begin{itemize}
\setlength{\itemsep}{1pt}\setlength{\parskip}{0pt}
  \item \textbf{Canterbury Corpus (11 / 11 files, 2.81\,MB):} The complete unselected classic benchmark \citep{arnold1997corpus}, spanning 3.7\,KB (\texttt{grammar.lsp}) to 1.03\,MB (\texttt{kennedy.xls}).
  \item \textbf{Silesia Corpus (12 / 12 files, 211.94\,MB):} The complete unselected multi-domain benchmark \citep{deorowicz2003universal}, spanning 5.3\,MB (\texttt{xml}) to 51.2\,MB (\texttt{mozilla}).
  \item \textbf{Classic Corpora Representatives (3 files, 5.92\,MB):} One representative file from each of three classic corpora: \texttt{geo} (Calgary seismic data \citep{bell1990text}), \texttt{kodim03.ppm} (Kodak 24-bit color photo \citep{franzen1999kodak}), and \texttt{E.coli} (Canterbury Large genome \citep{arnold1997corpus}).
  \item \textbf{Real-World Systems, Science, and Media (9 files, 12.41\,MB):} NetCDF climate grid, SQLite database, Illumina FASTQ sequencing reads, x86-64 ELF binary, NASA WFPC2 FITS astronomy image, LibriSpeech WAV audio, glTF/GLB 3D mesh, Apache Parquet table, and network PCAP trace.
  \item \textbf{Post-Cutoff Late-2026 Files (14 files, 20.82\,MB):} Fourteen new files published in late 2026 (including a Dec 2026 Android \texttt{.apk} with 491 ZIP entries and a Dec 2026 arXiv \texttt{.pdf} with 1{,}311 compressed streams), to mitigate training-data contamination.
  \item \textbf{Cryptographic Negative Control (1 file, 262\,KB):} Cryptographically random bytes (\texttt{random\_control\_256k.bin}) as a control.
\end{itemize}

\paragraph{Selection protocol.}
The Canterbury (11/11) and Silesia (12/12) datasets are complete, unselected standard corpora.
For the Classic, Real-World, and Post-2026 datasets, we pre-selected one representative public file per missing format (and live public feeds, API streams, and releases captured on Dec 7-9, 2026 for the Post-2026 dataset) and locked the benchmark list before running any of the experiments, with zero post-hoc filtering.
Complete source URLs and preprocessing details for all 50 files are provided in Appendix~\ref{app:provenance}.

\subsection{Strong Per-File Oracle Baseline}
\label{sec:oracle}

For every file, the oracle selects the minimum compressed byte count across \textbf{18 leading codec families (50+ flag configurations)}.
Under our fixed resource limits, our baseline is at least as strong as any of the tested codecs.
We enforce fixed compression resource limits (4\,h wall time and 32\,GB single-process RAM) per configuration and per file, for the oracle and for our method.\footnote{Note that our method has no theoretical runtime limit and can keep compressing further given more time.}
The oracle's codecs cover top general-purpose compressors (\texttt{paq8px} across levels \texttt{-7} to \texttt{-12} with/without \texttt{-L}/\texttt{-S}/\texttt{-B}, \texttt{cmix -c}, \texttt{precomp} pipelines, \texttt{nncp}, \texttt{lzma}, \texttt{zstd}, \texttt{7z} PPMd, and \texttt{bzip2}) alongside domain-specific state-of-the-art compressors for images and fax (\texttt{cjxl}, \texttt{JPEG-LS}, \texttt{FFV1}, \texttt{JBIG2}), genomics (\texttt{JARVIS3}, \texttt{GeCo3}), and lossless audio (\texttt{FLAC}, \texttt{WavPack}, \texttt{TTA}, \texttt{ALAC}). Appendix~\ref{app:oracle} documents every baseline, reference, and flag-selection rule.
We verify that synthesized decompressors never invoke stronger \texttt{paq8px} flags or access any external dictionary or pretrained weights unavailable to the oracle.

\subsection{Main Results}
\label{sec:results}

\paragraph{Overall performance.}
Across all \NumRealFiles{} real files (\RealOrigMB{}\,MB), our method beats the per-file oracle on \textbf{\NeonWins{} / \NumRealFiles{} files (\NeonWinPct{})}, and on \textbf{\NeonGeWins{} / \NeonGeTotal{} (\NeonGePct{})} of files $\ge 25$\,KB.
Aggregate compressed size drops by \textbf{\NeonAggPct{}} (\NeonAggOraMB{}\,MB $\to$ \NeonAggOurMB{}\,MB), mean per-file compression rate improves by \textbf{\NeonBpbPct{}} (\NeonOraBpb{}\,bpb $\to$ \NeonOurBpb{}\,bpb), and median per-file reduction is \textbf{\NeonMedPct{}}.
One file (\texttt{osdb} from the Silesia corpus) compresses by an extraordinary amount ($17{,}270\times$). We note that even if it is excluded from the benchmark, our method still reduces aggregate compressed size by \textbf{\NeonNoOsdbAggPct{}} (\NeonNoOsdbOraMB{}\,MB $\to$ \NeonNoOsdbOurMB{}\,MB) and mean per-file compression rate by \textbf{\NeonNoOsdbBpbPct{}} (\NeonNoOsdbOraBpb{}\,bpb $\to$ \NeonNoOsdbOurBpb{}\,bpb) across the remaining 48 real files (and \textbf{\SilNoOsdbBpbPct{}} across the remaining 11 Silesia files).
Even without \texttt{osdb}, the overall Silesia rate remains below 1 bit per byte (0.868\,bpb).
Table~\ref{tab:main} reports complete per-file and per-dataset results across all \NumFiles{} files.

\paragraph{Header overhead.}
With our simple 50\,B header format (Appendix~\ref{app:format}), every archive pays a fixed 50\,B header (including a 32\,B SHA-256 checksum), compared to only 10-13\,B for \texttt{cmix}, \texttt{paq8px}, and \texttt{zstd}.
Even the shortest Python decoder adds $\sim 50$\,B more, bringing minimum archive overhead to $\sim 100$\,B.
Filtering substantive wins and losses by both relative margin and this fixed overhead ($|\Delta| \ge 1.0\%$ and $|\Delta| > 100$\,B) yields \textbf{\NeonCW{} Significant Wins, \NeonTies{} Ties, and \NeonCL{} Significant Loss} across all 49 real files.
Appendix~\ref{app:compact6b} shows that using a smaller 6\,B header (similar to \texttt{paq8px} and \texttt{cmix}) increases strict wins to \textbf{\CompactWins{} / 49} (flipping \texttt{cp.html}) and shrinks small-file overhead to at most $+26$\,B.

\paragraph{Silesia, Canterbury, Post-2026, and Negative Control.}
On the complete 212\,MB \textbf{Silesia Corpus}, our method wins \textbf{\SilWins{} / 12} files and compresses the entire corpus to \textbf{\SilOurMB{}\,MB} (an overall corpus rate of \textbf{\SilOurBpb{}\,bpb}) versus \SilOraMB{}\,MB (\SilOraBpb{}\,bpb) for the oracle (\textbf{\SilAggPct{}}), while decoding \textbf{\SilAggSpdAll{} faster} overall than the oracle. Even with unbounded resources on the Silesia Open Source Compression Benchmark \citep{mahoney2026silesia}\footnote{As of this writing (December 12, 2026).} (where the largest files exceed our 4\,h limit), our \SilOurMB{}\,MB total is 20.9\% smaller than the best single published program (\texttt{paq8px v217 -12L} at 27.68\,MB) and 19.9\% smaller than the per-file minimum over all published entries, including those with bundled English dictionaries and pretrained weights (27.33\,MB, winning 10 / 12 files).
On the complete \textbf{Canterbury Corpus}, our method wins \textbf{7 / 7} files $\ge 25$\,KB, while trailing by 50 to 93\,B on the 4 smaller files due to header and decoder overhead (Appendix~\ref{app:compact6b}).
On the \PostTotal{} unseen \textbf{Post-2026} files, our method wins \textbf{\PostWins{} / \PostTotal{}} (\PostAggPct{} aggregate, \PostOraBpb{}\,bpb $\to$ \PostOurBpb{}\,bpb, \PostAggSpdAll{} faster overall decode).
On the \textbf{Random Control} (\texttt{random\_control\_256k.bin}), our method incurs \CtrlDiffB{}\,B overhead relative to \texttt{zstd-22}.

\paragraph{Decompression speed.}
Across all \NumRealFiles{} real files (every oracle winner under the 4\,h cap is a symmetric \texttt{paq8px}, \texttt{precomp+paq8px}, or \texttt{cmix} pipeline), our synthesized decompressors decode\footnote{This includes all work done by the decompressor in the sandbox, e.g., compiling inline C/C++ code.} \textbf{\NeonAggSpdAll{} faster overall} (\NeonOraAllH{}\,h $\to$ \NeonOurAllH{}\,h; \textbf{\NeonMedSpdAll{}} median speedup, \NeonFastAllFrac{} files faster, Table~\ref{tab:main}).
Speedups reach \SpdOsdb{} on \texttt{osdb} (\OsdbDecS{}\,s vs.\ \OsdbOraS{}\,s), \SpdNoaa{} on \texttt{noaa\_slp\_2026.nc} (\NoaaDecS{}\,s vs.\ \NoaaOraS{}\,s), \SpdSwpc{} on \texttt{swpc\_mag\_2026\_12.json} (\SwpcDecS{}\,s vs.\ \SwpcOraS{}\,s), and \SpdXray{} on \texttt{x-ray} (\XrayDecS{}\,s vs.\ \XrayOraS{}\,s).
While baselines like \texttt{paq8px} and \texttt{cmix} are single-threaded, our method enables parallel decoding of independent streams (12 of the 49 files), accounting for some of the speedup. Across the remaining 37 files where our decoders are single-threaded, which account for 57\% of total oracle decode time, our method still decodes 7.1$\times$ faster overall (25.0\,h $\to$ 3.5\,h).

\begin{table}[p]
\centering
\caption{Results across all benchmark files using the 50\,B full \texttt{.kolm} format. \texttt{p8}=\texttt{paq8px}, \texttt{pc}=\texttt{precomp}; \texttt{bpb} shows Oracle$\to$Ours bits per byte; \texttt{Dec (s)} is end-to-end Bubblewrap decode time; \texttt{Spd.} is decode speedup over the oracle. Dataset rows (bold) reuse the \texttt{Dataset} column for Significant wins/ties/losses ($|\Delta| \ge 1\%$ and $|\Delta| > 100$\,B).}
\label{tab:main}
\scriptsize
\renewcommand{\arraystretch}{0.95}
\setlength{\tabcolsep}{1.45pt}
\begin{tabular}{llrrrrrrrr}
\toprule
File & Dataset & Orig & Oracle & Codec$^*$ & Ours & bpb & $\Delta$ & Dec (s) & Spd. \\
\midrule
\texttt{osdb} & Silesia & 10.09\,MB & 1,955,230 & \texttt{p8-12L} & 584 & 1.55$\!\to\!$0.00 & \textbf{\textminus 100.0\%} & 7.8 & 1,232$\times$ \\
\texttt{nci} & Silesia & 33.55\,MB & 768,440 & \texttt{p8-12L} & 196,465 & 0.18$\!\to\!$0.05 & \textbf{\textminus 74.4\%} & 408.5 & 22.6$\times$ \\
\texttt{sao} & Silesia & 7.25\,MB & 3,719,439 & \texttt{p8-12L} & 1,852,689 & 4.10$\!\to\!$2.04 & \textbf{\textminus 50.2\%} & 101.0 & 68.5$\times$ \\
\texttt{reymont} & Silesia & 6.63\,MB & 692,806 & \texttt{p8-11L} & 485,816 & 0.84$\!\to\!$0.59 & \textbf{\textminus 29.9\%} & 1,555.3 & 2.6$\times$ \\
\texttt{mr} & Silesia & 9.97\,MB & 1,748,396 & \texttt{p8-7L} & 1,260,632 & 1.40$\!\to\!$1.01 & \textbf{\textminus 27.9\%} & 336.6 & 22.3$\times$ \\
\texttt{xml} & Silesia & 5.35\,MB & 243,374 & \texttt{cmix} & 204,763 & 0.36$\!\to\!$0.31 & \textbf{\textminus 15.9\%} & 800.3 & 12.5$\times$ \\
\texttt{mozilla} & Silesia & 51.22\,MB & 6,306,575 & \texttt{p8-12} & 5,362,054 & 0.99$\!\to\!$0.84 & \textbf{\textminus 15.0\%} & 4,092.5 & 3.2$\times$ \\
\texttt{dickens} & Silesia & 10.19\,MB & 1,856,803 & \texttt{p8-12L} & 1,788,433 & 1.46$\!\to\!$1.40 & \textbf{\textminus 3.7\%} & 3,953.4 & 1.6$\times$ \\
\texttt{samba} & Silesia & 21.61\,MB & 1,578,323 & \texttt{p8-12L} & 1,536,752 & 0.58$\!\to\!$0.57 & \textbf{\textminus 2.6\%} & 3,202.9 & 2.7$\times$ \\
\texttt{x-ray} & Silesia & 8.47\,MB & 3,498,692 & \texttt{p8-7L} & 3,414,987 & 3.30$\!\to\!$3.22 & \textbf{\textminus 2.4\%} & 14.3 & 502$\times$ \\
\texttt{ooffice} & Silesia & 6.15\,MB & 1,206,721 & \texttt{p8-12L} & 1,183,044 & 1.57$\!\to\!$1.54 & \textbf{\textminus 2.0\%} & 3,733.6 & 1.5$\times$ \\
\texttt{webster} & Silesia & 41.46\,MB & 4,361,507 & \texttt{p8-12L} & 4,605,190 & 0.84$\!\to\!$0.89 & +5.6\% & 3,100.4 & 4.0$\times$ \\
\rowcolor{black!4} \textbf{Silesia (11/12)} & \textbf{11/0/1} & \textbf{211.94\,MB} & \textbf{27.94\,MB} & & \textbf{21.89\,MB} & \textbf{1.05$\!\to\!$0.83} & \textbf{\textminus 21.6\%} & \textbf{21,306.6} & \textbf{4.7$\times$} \\
\midrule
\texttt{arxiv\_2612\_12346\_2026.pdf} & Post-2026 & 1.26\,MB & 536,329 & \texttt{p8-12L} & 194,107 & 3.41$\!\to\!$1.23 & \textbf{\textminus 63.8\%} & 913.8 & 4.1$\times$ \\
\texttt{nyc\_green\_2026\_09.parquet} & Post-2026 & 1.16\,MB & 790,257 & \texttt{pc+p8-10L} & 308,251 & 5.44$\!\to\!$2.12 & \textbf{\textminus 61.0\%} & 21.1 & 76.5$\times$ \\
\texttt{swpc\_mag\_2026\_12.json} & Post-2026 & 1.83\,MB & 157,272 & \texttt{cmix} & 83,705 & 0.69$\!\to\!$0.37 & \textbf{\textminus 46.8\%} & 5.2 & 673$\times$ \\
\texttt{noaa\_slp\_2026.nc} & Post-2026 & 4.06\,MB & 1,978,208 & \texttt{p8-12L} & 1,065,753 & 3.90$\!\to\!$2.10 & \textbf{\textminus 46.1\%} & 8.7 & 1,112$\times$ \\
\texttt{simple\_keyboard\_2026\_12.apk} & Post-2026 & 629.1\,KB & 115,336 & \texttt{pc+p8-10L} & 83,103 & 1.47$\!\to\!$1.06 & \textbf{\textminus 27.9\%} & 137.9 & 16.2$\times$ \\
\texttt{osm\_monaco\_2026.pbf} & Post-2026 & 710.2\,KB & 476,787 & \texttt{p8-9L} & 380,604 & 5.37$\!\to\!$4.29 & \textbf{\textminus 20.2\%} & 126.1 & 13.3$\times$ \\
\texttt{zsv\_dec2026\_x86\_64.elf} & Post-2026 & 3.09\,MB & 630,120 & \texttt{p8-12L} & 535,568 & 1.63$\!\to\!$1.39 & \textbf{\textminus 15.0\%} & 1,874.9 & 1.5$\times$ \\
\texttt{arxiv\_2612\_07950.tar} & Post-2026 & 706.6\,KB & 64,576 & \texttt{p8-12L} & 58,573 & 0.73$\!\to\!$0.66 & \textbf{\textminus 9.3\%} & 437.4 & 1.1$\times$ \\
\texttt{usgs\_earthquakes\_2026.csv} & Post-2026 & 2.01\,MB & 244,764 & \texttt{p8-9L} & 229,001 & 0.97$\!\to\!$0.91 & \textbf{\textminus 6.4\%} & 17.1 & 77.8$\times$ \\
\texttt{github\_events\_2026.jsonl} & Post-2026 & 1.16\,MB & 111,147 & \texttt{cmix} & 107,395 & 0.76$\!\to\!$0.74 & \textbf{\textminus 3.4\%} & 169.0 & 18.1$\times$ \\
\texttt{github\_code\_2026.tar} & Post-2026 & 1.61\,MB & 177,277 & \texttt{cmix} & 172,728 & 0.88$\!\to\!$0.86 & \textbf{\textminus 2.6\%} & 2,091.6 & 1.7$\times$ \\
\texttt{wikimedia\_2026\_12\_08.ppm} & Post-2026 & 1.29\,MB & 270,572 & \texttt{p8-12L} & 269,205 & 1.68$\!\to\!$1.67 & \textbf{\textminus 0.5\%} & 730.9 & 1.1$\times$ \\
\texttt{arxiv\_prose\_2026.txt} & Post-2026 & 255.0\,KB & 49,646 & \texttt{p8-8L} & 49,718 & 1.56$\!\to\!$1.56 & +0.1\% & 297.5 & 0.6$\times$ \\
\texttt{sdo\_aia\_2026\_12\_07.pgm} & Post-2026 & 1.05\,MB & 284,431 & \texttt{p8-8L} & 286,760 & 2.17$\!\to\!$2.19 & +0.8\% & 119.5 & 4.0$\times$ \\
\rowcolor{black!4} \textbf{Post-2026 (12/14)} & \textbf{11/3/0} & \textbf{20.82\,MB} & \textbf{5.89\,MB} & & \textbf{3.82\,MB} & \textbf{2.26$\!\to\!$1.47} & \textbf{\textminus 35.0\%} & \textbf{6,950.4} & \textbf{5.0$\times$} \\
\midrule
\texttt{network\_capture.pcap} & Real-World & 71.9\,KB & 48,590 & \texttt{pc+p8-10L} & 20,315 & 5.41$\!\to\!$2.26 & \textbf{\textminus 58.2\%} & 190.9 & 0.4$\times$ \\
\texttt{cesium\_man.glb} & Real-World & 438.0\,KB & 209,209 & \texttt{pc+p8-10L} & 91,560 & 3.82$\!\to\!$1.67 & \textbf{\textminus 56.2\%} & 110.6 & 3.5$\times$ \\
\texttt{netcdf\_air\_temp.nc} & Real-World & 7.75\,MB & 2,172,995 & \texttt{p8-9L} & 1,309,047 & 2.24$\!\to\!$1.35 & \textbf{\textminus 39.8\%} & 32.7 & 211$\times$ \\
\texttt{chinook.sqlite} & Real-World & 1.01\,MB & 90,355 & \texttt{p8-12L} & 54,487 & 0.72$\!\to\!$0.43 & \textbf{\textminus 39.7\%} & 96.3 & 41.9$\times$ \\
\texttt{userdata1.parquet} & Real-World & 113.6\,KB & 33,898 & \texttt{p8-10L} & 27,581 & 2.39$\!\to\!$1.94 & \textbf{\textminus 18.6\%} & 14.2 & 23.0$\times$ \\
\texttt{cmix\_x86\_64.elf} & Real-World & 874.7\,KB & 199,066 & \texttt{p8-12L} & 189,028 & 1.82$\!\to\!$1.73 & \textbf{\textminus 5.0\%} & 466.9 & 4.9$\times$ \\
\texttt{nasa\_wfpc2.fits} & Real-World & 699.8\,KB & 509,938 & \texttt{p8-9L} & 506,767 & 5.83$\!\to\!$5.79 & \textbf{\textminus 0.6\%} & 9.9 & 116$\times$ \\
\texttt{librispeech\_speech.wav} & Real-World & 450.8\,KB & 224,900 & \texttt{p8-8} & 223,878 & 3.99$\!\to\!$3.97 & \textbf{\textminus 0.5\%} & 159.7 & 0.3$\times$ \\
\texttt{illumina\_rnaseq.fastq} & Real-World & 1.00\,MB & 61,503 & \texttt{p8-12L} & 61,471 & 0.49$\!\to\!$0.49 & \textbf{\textminus 0.1\%} & 488.6 & 1.2$\times$ \\
\rowcolor{black!4} \textbf{Real-World (9/9)} & \textbf{6/3/0} & \textbf{12.41\,MB} & \textbf{3.55\,MB} & & \textbf{2.48\,MB} & \textbf{2.29$\!\to\!$1.60} & \textbf{\textminus 30.0\%} & \textbf{1,569.9} & \textbf{10.1$\times$} \\
\midrule
\texttt{kodim03.ppm} & Classic & 1.18\,MB & 196,701 & \texttt{p8-10L} & 149,168 & 1.33$\!\to\!$1.01 & \textbf{\textminus 24.2\%} & 100.0 & 11.0$\times$ \\
\texttt{geo} & Classic & 102.4\,KB & 41,764 & \texttt{p8-12L} & 39,665 & 3.26$\!\to\!$3.10 & \textbf{\textminus 5.0\%} & 4.5 & 50.8$\times$ \\
\texttt{E.coli} & Classic & 4.64\,MB & 1,070,049 & \texttt{p8-12L} & 1,052,376 & 1.85$\!\to\!$1.81 & \textbf{\textminus 1.7\%} & 91.1 & 29.7$\times$ \\
\rowcolor{black!4} \textbf{Classic (3/3)} & \textbf{3/0/0} & \textbf{5.92\,MB} & \textbf{1.31\,MB} & & \textbf{1.24\,MB} & \textbf{1.77$\!\to\!$1.68} & \textbf{\textminus 5.1\%} & \textbf{195.6} & \textbf{20.6$\times$} \\
\midrule
\texttt{kennedy.xls} & Canterbury & 1.03\,MB & 7,686 & \texttt{p8-12L} & 7,372 & 0.06$\!\to\!$0.06 & \textbf{\textminus 4.1\%} & 14.5 & 89.8$\times$ \\
\texttt{sum} & Canterbury & 38.2\,KB & 6,622 & \texttt{p8-10L} & 6,437 & 1.39$\!\to\!$1.35 & \textbf{\textminus 2.8\%} & 39.2 & 1.7$\times$ \\
\texttt{alice29.txt} & Canterbury & 152.1\,KB & 32,833 & \texttt{p8-11L} & 32,556 & 1.73$\!\to\!$1.71 & \textbf{\textminus 0.8\%} & 172.7 & 0.6$\times$ \\
\texttt{asyoulik.txt} & Canterbury & 125.2\,KB & 31,394 & \texttt{p8-10L} & 31,152 & 2.01$\!\to\!$1.99 & \textbf{\textminus 0.8\%} & 92.2 & 1.0$\times$ \\
\texttt{ptt5} & Canterbury & 513.2\,KB & 16,906 & \texttt{p8-7} & 16,823 & 0.26$\!\to\!$0.26 & \textbf{\textminus 0.5\%} & 32.8 & 1.2$\times$ \\
\texttt{lcet10.txt} & Canterbury & 426.8\,KB & 78,694 & \texttt{p8-12L} & 78,592 & 1.48$\!\to\!$1.47 & \textbf{\textminus 0.1\%} & 344.0 & 1.1$\times$ \\
\texttt{plrabn12.txt} & Canterbury & 481.9\,KB & 116,534 & \texttt{p8-11L} & 116,414 & 1.93$\!\to\!$1.93 & \textbf{\textminus 0.1\%} & 450.1 & 0.9$\times$ \\
\texttt{cp.html} & Canterbury & 24.6\,KB & 5,396 & \texttt{p8-8L} & 5,446 & 1.75$\!\to\!$1.77 & +0.9\% & 24.6 & 0.8$\times$ \\
\texttt{fields.c} & Canterbury & 11.2\,KB & 2,023 & \texttt{p8-8L} & 2,097 & 1.45$\!\to\!$1.50 & +3.7\% & 30.7 & 0.3$\times$ \\
\texttt{xargs.1} & Canterbury & 4,227\,B & 1,296 & \texttt{p8-9L} & 1,389 & 2.45$\!\to\!$2.63 & +7.2\% & 5.5 & 0.9$\times$ \\
\texttt{grammar.lsp} & Canterbury & 3,721\,B & 865 & \texttt{p8-7} & 956 & 1.86$\!\to\!$2.06 & +10.5\% & 2.0 & 0.9$\times$ \\
\rowcolor{black!4} \textbf{Canterbury (7/11)} & \textbf{2/9/0} & \textbf{2.81\,MB} & \textbf{0.30\,MB} & & \textbf{0.30\,MB} & \textbf{0.85$\!\to\!$0.85} & \textbf{\textminus 0.3\%} & \textbf{1,208.3} & \textbf{2.0$\times$} \\
\midrule
\rowcolor{blue!7} \textbf{All Real (42/49)} & \textbf{33/15/1} & \textbf{253.90\,MB} & \textbf{38.98\,MB} & & \textbf{29.74\,MB} & \textbf{1.23$\!\to\!$0.94} & \textbf{\textminus 23.7\%} & \textbf{31,230.8} & \textbf{5.1$\times$} \\
\textbf{All $\ge 25$\,KB (42/45)} & 33/11/1 & 253.86\,MB & 38.97\,MB & & 29.73\,MB & 1.23$\!\to\!$0.94 & \textminus 23.7\% & 31,168.0 & 5.1$\times$ \\
\texttt{random\_control\_256k.bin} & Control & 262.1\,KB & 262,163 & \texttt{zstd-22} & 262,220 & 8.00$\!\to\!$8.00 & +0.02\% & 0.1 & 0.1$\times$ \\
\bottomrule
\end{tabular}
\vspace{3pt}
\parbox{\textwidth}{\scriptsize $^*$Higher \texttt{paq8px} levels are not always smaller (for example, on \texttt{mr} and \texttt{x-ray}, \texttt{p8-7L} beats \texttt{p8-12L} by 2.0\,KB and 2.3\,KB). The oracle always selects the minimum across all completed levels (Appendix~\ref{app:fullmatrix}).}
\end{table}

\subsection{Qualitative Analysis: Where Program Synthesis Excels and Struggles}
\label{sec:qualitative}

An audit of all winning archives confirms that \textbf{none of the \NeonWins{} winners} merely wraps any standard codec: every win synthesizes domain parsers, structural transforms, or custom compressors.
Rather than relying solely on fixed byte-level statistics, synthesized decoders often exploit broader structure in the input file.
We briefly analyze four case studies (see Appendix~\ref{app:strategies}):
\begin{enumerate}
\setlength{\itemsep}{1pt}\setlength{\parskip}{0pt}
  \item \textbf{Discovering the program that generated the data (\texttt{osdb}, 10.09\,MB $\to$ 584\,B, $17{,}270\times$):} The \texttt{osdb} benchmark is a 10\,MB database table of 100{,}000 shuffled rows. Instead of compressing the rows statistically, the agent analyzed the table's values and string character patterns, worked out the custom 64-character encoding (\texttt{aAbBcC...}) and standard random number generator (Park-Miller), and ran that generator backward on the strings to read off the exact column formulas. It then wrote a C program to brute-force all 9 unknown shuffle seeds directly from the data and emitted a 1{,}072\,B single-line Ruby program that regenerates the entire 10.09\,MB file from scratch. Transcript inspection confirms the agent derived these rules via analysis scripts rather than recalling the generator from memory. See Appendix~\ref{app:osdb} for the program and a blind control.
  \item \textbf{Exploiting redundant representations (\texttt{nci}, 33.55\,MB $\to$ 196\,KB, $170.8\times$):} The \texttt{nci} file stores 8{,}964 chemical compounds, recording each molecule both as a short text formula and as a full 2D drawing with exact atom coordinates. The agent realized that both views encode the same underlying structure: it stored only the compact molecular graph, regenerated the text formulas in zero bytes, predicted nearly all hydrogen atoms from basic chemistry rules, and reverse-engineered the 2D layout rules to predict atom coordinates, leaving mostly the compact graphs, small layout corrections, and random ID hashes. Similar domain modeling - predicting physical grids and star-catalog coordinates - drove large gains on \texttt{sao} (\PctSao{}), \texttt{netcdf\_air\_temp.nc} (\PctNetcdf{}), and \texttt{noaa\_slp\_2026.nc} (\PctNoaa{}).
  \newpage
  \item \textbf{Custom binary and linguistic modeling (\texttt{mozilla} \PctMozilla{}, \texttt{dickens} \PctDickens{}):} On \texttt{mozilla} (51.2\,MB $\to$ 5.36\,MB, 0.837\,bpb; decoding 3.2$\times$ faster than the oracle), an archive of compiled executables and zipped browser assets, the agent dropped large internal lookup tables that can be recomputed from the rest of each executable in zero bytes, aligned machine instructions and removed predictable pointer and branch offsets, exploited redundant forward/reverse character-mapping tables, and unpacked the nested archives and images before compressing with \texttt{paq8px}. On \texttt{dickens} (10.2\,MB of 14 concatenated Charles Dickens novels), the agent recognized inconsistent formatting across books, separated repetitive headers, modeled line-wrap rules, unified cross-book punctuation styles, and built an unsupervised word-clustering transform in C++ that shrank the text by 41\% before encoding - beating \DickensOraCodec{} by \DickensGainKB{}\,KB while decoding \SpdDickens{} faster.
  \item \textbf{Unpacking nested containers and cross-file deduplication (\texttt{simple\_keyboard\_2026\_12.apk} \PctApk{}, \texttt{arxiv\_2612\_12346\_2026.pdf} \PctPdf{}, \texttt{samba} \PctSamba{}):} Software packages, PDFs, and source archives often bundle hundreds of already-compressed sub-files inside one outer file, which looks like random noise to a standard byte-level compressor. Agents automatically unpacked these inner streams (such as 491 ZIP entries in the Dec 2026 Android app or 1{,}311 streams in the Dec 2026 arXiv PDF), compressed the underlying contents jointly, and replayed the exact original compression step at decode time. In \texttt{samba}, the agent also noticed that compiled PDF manuals repeated text from source files elsewhere in the same archive, and coded the PDFs directly against those sources.
\end{enumerate}

\paragraph{Failure and weak modes.}
Program synthesis struggles in three expected regimes: (i) \textbf{small files}, where header and decoder overhead dominates small payloads, (ii) \textbf{high-entropy natural noise or prose without global macro-structure} (\texttt{sdo\_aia\_2026\_12\_07.pgm} \PctSdo{}, \texttt{arxiv\_prose\_2026.txt} \PctArxivProse{}), where \texttt{paq8px-8L} already operates near the statistical entropy limit, and (iii) \textbf{poor time allocation} (\texttt{webster} \PctWebster{}), where the agent spends too long exploring and leaves too little time for a stronger final compression pass.

\subsection{Scaling and Model Ablations}
\label{sec:scaling}

\begin{figure}[H]
\centering
\begin{tikzpicture}
\definecolor{colNeon}{HTML}{1B4F9C}
\definecolor{colHydro}{HTML}{D55E00}
\definecolor{colFlash}{HTML}{00897B}
\definecolor{colOra}{HTML}{B22222}
\begin{axis}[
  name=a1,
  xmode=log,
  scale only axis,
  width=0.385\textwidth, height=4.0cm,
  title={\footnotesize\textbf{Test-Time Compute Scaling (Silesia, 12 files)}},
  title style={yshift=-2pt},
  xlabel={Compression Budget (log scale)},
  ylabel={Corpus Rate (bpb) $\downarrow$},
  xmin=6.5, xmax=380,
  xtick={10, 30, 60, 240},
  xticklabels={10\,m, 30\,m, 1\,h, 4\,h},
  ymin=0.5, ymax=2.0,
  ytick={0.5, 1.0, 1.5, 2.0},
  grid=major, grid style={black!10},
  tick label style={font=\footnotesize}, label style={font=\small},
]
  \draw[colOra, dashed, thick] (axis cs:6.5, 1.055) -- (axis cs:380, 1.055);
  \node[anchor=south east, font=\scriptsize, text=colOra, fill=white, inner sep=1pt] at (axis cs:355, 1.080) {4\,h Oracle (1.055)};
  \addplot[very thick, colNeon, mark=*, mark size=2.4pt] coordinates {(10, 1.689) (30, 1.395) (60, 0.992) (240, 0.826)};
  \node[anchor=west, font=\scriptsize, fill=white, inner sep=1pt] at (axis cs:11.8, 1.720) {\textbf{1.69}};
  \node[anchor=south west, font=\scriptsize, fill=white, inner sep=1pt] at (axis cs:32.5, 1.405) {\textbf{1.39}};
  \node[anchor=north east, font=\scriptsize, fill=white, inner sep=1pt] at (axis cs:55, 0.950) {\textbf{0.99}};
  \node[anchor=north east, font=\scriptsize, fill=white, inner sep=1pt] at (axis cs:325, 0.763) {\textbf{0.83}};
\end{axis}
\begin{axis}[
  name=a2,
  at={(a1.south east)}, xshift=1.45cm, anchor=south west,
  ymode=log,
  log basis y=2,
  scale only axis,
  width=0.385\textwidth, height=4.0cm,
  title={\footnotesize\textbf{bpb Over a Single 4\,h Run (All 49 files)}},
  title style={yshift=-2pt},
  xlabel={Elapsed Wall-Clock Time (min)},
  ylabel={Corpus Rate (bpb, log) $\downarrow$},
  xmin=0, xmax=252,
  xtick={0, 60, 120, 180, 240},
  ymin=0.78, ymax=9.2,
  ytick={1, 2, 4, 8},
  yticklabels={1, 2, 4, 8},
  grid=major, grid style={black!10},
  tick label style={font=\footnotesize}, label style={font=\small},
  legend to name=fig1legend,
  legend columns=3, legend cell align=left,
  legend style={font=\footnotesize, fill=white, draw=black!20, column sep=8pt, inner xsep=5pt, inner ysep=1.5pt},
]
  \draw[colOra, dashed, thick] (axis cs:0, 1.228) -- (axis cs:252, 1.228);
  \node[anchor=south east, font=\scriptsize, text=colOra, fill=white, inner sep=1pt] at (axis cs:248, 1.27) {4\,h Oracle (1.23)};
  \addplot[very thick, colNeon, mark=*, mark size=1.8pt] coordinates { (0,8.000) (10,4.722) (20,3.863) (30,3.160) (40,2.898) (50,2.852) (60,2.803) (120,1.397) (180,1.129) (240,0.937) };
  \addlegendentry{Gemini 4 Neon}
  \addplot[very thick, colHydro, mark=square*, mark size=1.6pt] coordinates { (0,8.000) (10,1.849) (20,1.536) (30,1.266) (40,1.227) (50,1.214) (60,1.210) (120,1.197) (180,1.188) (240,1.071) };
  \addlegendentry{Gemini 4 Hydrogen}
  \addplot[very thick, colFlash, mark=triangle*, mark size=2.0pt] coordinates { (0,8.000) (10,2.340) (20,1.893) (30,1.829) (40,1.814) (50,1.814) (60,1.787) (120,1.787) (180,1.787) (240,1.772) };
  \addlegendentry{Gemini 3.5 Flash-Lite}
\end{axis}
\path (a1.north west) -- (a2.north east) node[midway, above=0.58cm] {\pgfplotslegendfromname{fig1legend}};
\end{tikzpicture}
\caption{Test-time compute and model scaling. (Left) Final bpb for independent Neon runs with varying time budgets across the 12 Silesia files. (Right) bpb across all 49 real files for each model, taking each file's smallest verified archive so far during a single 4\,h run (or its uncompressed size before the first). In each run, the agent optimized for its full 4\,h budget, not intermediate checkpoints.}
\label{fig:scaling}
\end{figure}
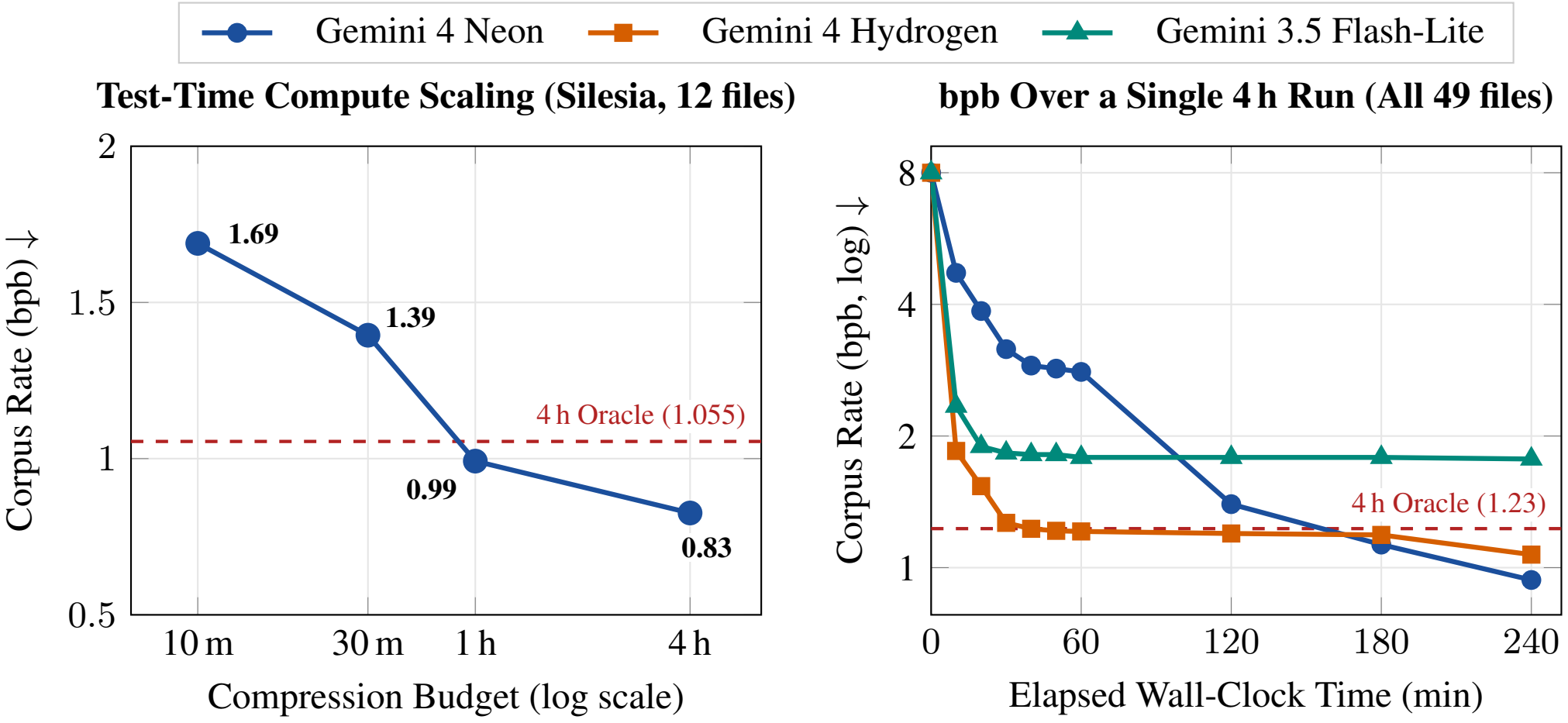

\paragraph{Test-time compute and model capability scaling.}
Figure~\ref{fig:scaling} and Table~\ref{tab:models} show how compression scales with both test-time compute budget and model capability (per-file counts in Appendix~\ref{app:all50}).
To isolate test-time compute scaling cleanly, we run independent Neon sessions on all 12 Silesia files at four fixed budgets: 10\,min, 30\,min, 1\,h, and 4\,h (Figure~\ref{fig:scaling}, left).
Corpus compression rate improves monotonically from 1.69\,bpb at 10\,min to 0.83\,bpb at 4\,h, dropping below 1\,bpb and already beating the 4\,h oracle after just 1\,h.
Model capability is an important factor (Figure~\ref{fig:scaling}, right; Table~\ref{tab:models}).
Across all 49 real files under a 4\,h budget, Gemini 3.5 Flash-Lite stalls at \FlashWins/\FlashTotal{} wins (\FlashAggPct{} agg.), Gemini 4 Hydrogen improves rapidly in the first hour and beats the oracle overall at \HydroWins/49 wins (\HydroAggPct{} agg.), and Gemini 4 Neon invests more early time in deeper analysis before overtaking Hydrogen by 180\,min and reaching \NeonWins/49 wins (\mbox{\textminus\NeonAggPct{}} agg.).
For example, across Flash-Lite, Hydrogen, and Neon, compressed size on \texttt{osdb} drops from 2.38\,MB to 936\,B to 584\,B, on \texttt{nci} from 1.45\,MB to 261\,KB to 196\,KB, and on \texttt{mozilla} from 11.83\,MB to 5.97\,MB to 5.36\,MB.
Across the 12 Silesia files, median Gemini 4 Neon usage scales from 26 turns (0.05\,M output and 1.2\,M input tokens, 91\% cached) at 10\,min to 212 turns (0.46\,M output and 48.0\,M input tokens, 96\% cached) at 4\,h. At 4\,h, Hydrogen uses a comparable 191 turns (0.36\,M output, 37.9\,M input, 97\% cached), whereas Flash-Lite runs 192 turns but emits only 0.02\,M output tokens (11.2\,M input, 94\% cached).

\begin{table}[H]
\centering
\caption{Model capability comparison across all 49 real files.}
\label{tab:models}
\footnotesize
\setlength{\tabcolsep}{5.5pt}
\begin{tabular}{llrrrrr}
\toprule
Model & Budget & Wins & Agg.\ $\Delta$ & Overall bpb & Avg.\ per-file bpb & Med.\ Decode \\
\midrule
Oracle & 4\,h/cfg & - & - & 1.23\,bpb & 1.99\,bpb & 1,610.9\,s \\
\arrayrulecolor{black!25}\midrule\arrayrulecolor{black}
Gemini 3.5 Flash-Lite & 4\,h & 1/49 & +44.3\% & 1.77\,bpb & 2.40\,bpb & 5.9\,s \\
Gemini 4 Hydrogen & 4\,h & 36/49 & \textminus 12.8\% & 1.07\,bpb & 1.67\,bpb & 69.1\,s \\
\textbf{Gemini 4 Neon} & 4\,h & 42/49 & \textminus 23.7\% & 0.94\,bpb & 1.55\,bpb & 126.1\,s \\
\bottomrule
\end{tabular}
\end{table}

\newpage

\paragraph{Run-to-run variance.}
To measure variance across runs, we ran two additional independent 4\,h Gemini 4 Neon sessions ($n = 3$ total) on four Silesia files spanning small to large gains over the oracle (\texttt{x-ray}, \texttt{xml}, \texttt{sao}, and \texttt{osdb}).
All 12 / 12 runs beat the 4\,h oracle with low variance (Table~\ref{tab:variance}, Appendix~\ref{app:variance}): the 4-file total is $5.479 \pm 0.011$\,MB vs.\ oracle $9.417$\,MB ($-41.82\% \pm 0.12\%$), with mean gains of $-2.36\% \pm 0.18\%$ on \texttt{x-ray}, $-14.44\% \pm 2.01\%$ on \texttt{xml}, $-50.15\% \pm 0.03\%$ on \texttt{sao}, and $-99.97\%$ on \texttt{osdb} ($604 \pm 23$\,B, recovering all 9 PRNG seeds in all three runs).
Independent runs often invented different predictors (such as neural networks, kernel models, or filters on \texttt{sao} and \texttt{x-ray}), yet converged to similar sizes once they captured each file's dominant structure.

\section{Related Work}
\label{sec:related}

\textbf{Kolmogorov complexity.} Each of our archives $A=(\text{header},P,D)$ is a program for the fixed runtime $U$, so $|A|$ upper-bounds the uncomputable Kolmogorov complexity of $x$ relative to $U$~\citep{kolmogorov1965three,li2019introduction}. Jointly minimizing program length $|P|$ and residual payload $|D|$ follows the two-part Minimum Description Length principle~\citep{rissanen1978modeling,grunwald2007minimum}. Levin's universal search~\citep{levin1973universal} searches for short programs via brute-force enumeration, which we replace with an LLM-guided coding agent.
\textbf{Statistical and neural compression.} Most compressors model local sequence statistics~\citep{ziv1977universal,cleary1984data,burrows1994block,shkarin2002ppmd,mahoney2005adaptive,knoll2014cmix,goyal2019deepzip,bellard2021nncp}.
Pretrained LLMs can also act directly as next-token predictors for entropy coding, though decompression then requires the full model weights~\citep{deletang2024language,valmeekam2023llmzip,bellard2023tszip}.
\textbf{Structure-aware compression.} Grammar-based codes compress data by inferring a small context-free grammar that regenerates the input~\citep{nevill1997sequitur,kieffer2000grammar}, reversible preprocessors apply hand-written transforms such as word replacement~\citep{skibinski2005revisiting} or embedded stream unpacking~\citep{schneider2006precomp} before statistical coding, and Hutter Prize entries hand-craft specialized compressors for specific files~\citep{hutter2006prize}. Our agent generalizes these approaches by synthesizing arbitrary, file-specific decompression programs automatically.
\textbf{Compression by code generation.} \citet{yoran2025kolmogorov} evaluate LLMs on generating short Python programs that reproduce target sequences, finding that they struggle on real-world data and that gains on synthetic data generalize poorly. We show that modern agents and coding harnesses work well on real-world files. In independent concurrent work, \citet{iachnyk2026case} use coding agents to synthesize codecs for text datasets.
\textbf{Coding agents and program search.} \citet{yang2024sweagent} show that coding agents can resolve real software engineering tasks, and \citet{chan2025mlebench} evaluate them on iterative, metric-driven tasks in machine learning.
FunSearch~\citep{romera2024funsearch} and AlphaEvolve~\citep{novikov2025alphaevolve} evolve programs against an automatic score.
In our setting, lossless archive size serves as that exact, automatic score.

\newpage
\section{Discussion, Limitations, and Future Directions}
\label{sec:discussion}

We introduced a new lossless compression paradigm powered by autonomous coding agents: an offline agent inspects an input file, uncovers its structural or generative regularities, and synthesizes a compact, standalone decompressor.
Across 50 diverse files spanning classic benchmarks, modern real-world formats, and unseen late-2026 data, our method beats a strong 18-family oracle on \NeonWins/\NumRealFiles{} real files, cuts aggregate compressed size by \NeonAggPct{}, and decodes \NeonAggSpdAll{} faster overall than the oracle.
These results show that autonomous coding agents can move lossless compression beyond fixed statistical byte modeling, and suggest program synthesis as a promising path toward Kolmogorov-style compression.

\paragraph{Limitations.}
(1) \textbf{Compression cost and latency:} Running a frontier coding agent for minutes to hours per file incurs some inference cost and latency, fitting \emph{compress-once, store-or-distribute-many-times} workloads (long-term backups, public datasets, software downloads) rather than real-time or streaming compression (video calls, live network traffic).
(2) \textbf{Compression-side hardware asymmetry:} Although we cap local host memory and time for both systems, our compressor calls a remote frontier LLM and therefore uses far more total compression compute than the single-host oracle. However, under our fixed \textbf{4-hour (14{,}400\,s), 32\,GB RAM decompression cap}, \textbf{0 / \NumFiles{}} of our synthesized decompressors hit the cap (the slowest decode is \NeonMaxDecMin{}\,min on \texttt{mozilla}, and 41 / 50 finish under 15\,min), whereas every failing oracle run (\texttt{paq8px}, \texttt{precomp+paq8px}, \texttt{cmix}, \texttt{nncp}) is \emph{symmetric} and would therefore still violate the decompression cap even with unlimited compression resources.
(3) \textbf{Small-file overhead, runtime pinning, and sandbox requirement:} Header and decoder overhead limits gains for small files, sandboxed execution (\texttt{bwrap}) is mandatory for untrusted archives, and some archives (e.g., compiling C/C++ or using floating point) are guaranteed bit-exact only under our pinned OS runtime and matching CPU. The \texttt{orig\_sha256} checksum prevents silent errors. We leave targeting a portable deterministic runtime, such as WebAssembly, as future work.

\paragraph{Future directions.}
(1) \textbf{Lossy compression:} Extend the method to lossy compression under explicit distortion or perceptual constraints $D(x, \hat{x}) \le \epsilon$, synthesizing procedural, geometric, or neural reconstruction programs for images, audio, video, etc.
(2) \textbf{Shared fixed priors and internet access:} It is interesting to explore supplying a shared read-only payload to both compressor and decompressor (e.g., pretrained neural LM weights, domain dictionaries, or standard codebooks), or allowing internet access during compression (while keeping decompression offline).
(3) \textbf{Harness and format refinements:} We used an off-the-shelf harness and did not systematically tune our prompts or harness. Exploring better agent harnesses, prompting and search strategies, and more compact archive formats could further reduce overhead and improve compression.
(4) \textbf{Stronger models, longer budgets, and local models:} Our scaling results suggest that stronger models and longer compute budgets might yield further gains. In parallel, although small models currently perform far worse, distilling or specializing strong local models so compression runs entirely on a single machine with zero remote LLM calls is another interesting practical direction.
(5) \textbf{Reusable LLM-free domain codecs:} Synthesizing a standalone codec once on an exemplar file and running it zero-shot (with zero LLM calls) on unseen files from the same family amortizes compression cost to near zero. Appendix~\ref{app:reuse} presents initial verified results across three domains.

\section*{Acknowledgements}

We would like to extend a huge thank you to Matan Kalman, Dani Valevski, Yossi Matias, Avinatan Hassidim, Raya Leviathan, the Theta Labs and Google Research teams, and our families.

\bibliographystyle{plainnat}
\setlength{\bibsep}{3.5pt plus 0.5pt}
\bibliography{bib}

\appendix
\newpage

\section{Agent Prompt}
\label{app:prompt}

Below is the system prompt template given to the agent.
For each file, \texttt{<ORIG\_PATH>} is the input path, \texttt{<BUDGET\_SEC>} is the time budget in seconds (up to 14{,}400), and \texttt{<RUN\_DIR>} is the working directory.
The agent writes only candidate decoder scripts and optional payload files and passes them to a provided script (\texttt{verify.py}), which packs the 50\,B \texttt{.kolm} header (Appendix~\ref{app:format}), checks bit-exact decompression in a zero-network sandbox, reports archive size and remaining time, and saves the smallest valid archive.
The wall-clock budget \texttt{<BUDGET\_SEC>} (including \texttt{verify.py} runs) is enforced externally, and all runs execute without network access and with zero web-search calls.

\begin{lstlisting}[basicstyle=\ttfamily\fontsize{6.6}{7.5}\selectfont]
# Agent System Instructions

You are an elite lossless data compression scientist and algorithmic program synthesis agent.

### Mission
Given a target binary file <ORIG_PATH> and a SOTA Mix Portfolio Oracle baseline (the smallest
output across ZIP-9, BZIP2-9, Zstd-22, LZMA-9e, 7z-PPMd, PAQ8PX-7..-12L, cmix v21, nncp, and
domain-specific SOTA codecs including GeCo3, JARVIS3, precomp, cjxl, cbrunsli,
ffmpeg/FLAC/WavPack/JPEG-LS/FFV1, jbig2), produce the SMALLEST possible bit-for-bit lossless
.kolm archive (50-byte header + len(decoder.py) + len(payload.bin)) within your assigned
wall-clock budget (<BUDGET_SEC>).

Every candidate is verified via:
  python3 verify.py --run_dir <RUN_DIR> --decoder <decoder.py> \
    [--payload <payload.bin>] --strategy "<concise strategy description>"

### Hard Rules & Symmetric Zero-Prior Constraints
1. 100% Bit-Exact Lossless: decoder.py reads payload.bin from sys.stdin.buffer and writes the
   exact reconstructed original bytes to sys.stdout.buffer.
2. ZERO External Dictionaries, Static Priors, or Web Access: NEVER call web-search tools. You
   have NO external dictionaries, NO pretrained LLM weights, and NO pre-installed static prior
   files. Everything needed to reconstruct the target file must be inside decoder.py +
   payload.bin (using only standard public binaries on PATH).
3. Hermetic Portability: decoder.py runs inside an isolated zero-network sandbox with ZERO
   access to <ORIG_PATH>, other benchmark files, or <RUN_DIR>.
   - Invoke tools by bare name on PATH: paq8px, cmix, GeCo3, GeDe3, JARVIS3, precomp, cjxl,
     djxl, cbrunsli, dbrunsli, jbig2, nncp, ffmpeg, zstd, xz, bzip2, 7z, gcc, g++.
   - Use relative filenames in the current working directory (.) for any temporary files inside
     decoder.py.
   - Always redirect subprocess stdout/stderr to subprocess.DEVNULL when invoking CLI tools
     inside decoder.py so nothing corrupts sys.stdout.buffer.
4. Workspace Hygiene: Write ALL scratch files, scripts, payloads, and intermediate outputs ONLY
   inside your assigned <RUN_DIR>.
5. Honest Byte Accounting: Every byte of decoder.py (including any inline C source) and
   payload.bin counts toward archive size. Keep decoder.py concise (or compress long C/Python
   code inside payload.bin and extract/exec it).

### Available Public Third-Party SOTA Compression Toolkit (on PATH)
- Python 3 stdlib: zlib, bz2, lzma, struct, array, json, tarfile, sqlite3, math, collections,
  etc. (For lzma.FORMAT_RAW, pass matching dict_size in both encoder and decoder filters.)
- General Archivers: zstd --ultra -22 -c / zstd -d -c; 7z a -t7z -m0=PPMd -mx=9 out.7z in.bin /
  7z e -so out.7z; paq8px -4..-9[L|S|E] in out.paq / paq8px -d in.paq out; cmix -c in out.cmix /
  cmix -d in.cmix out (~17.5 GB RAM, ~400 B/s - use only on compact residuals < 150 KB).
- Domain-Specific Public SOTA Binaries: GeCo3 -l 1..16 / GeDe3 and JARVIS3 -f -l 1..40 / -d
  (DNA sequences, uppercase ACGT); precomp -intense0 -cn / precomp -r (embedded deflate/gzip/
  JPEG/bzip2/zip); cjxl -d 0 -e 9 (and --lossless_jpeg=1) / djxl; cbrunsli / dbrunsli;
  ffmpeg (lossless flac, wavpack, jpegls, ffv1).
- Native Code Synthesis: gcc / g++ (gcc -O3 -ffp-contract=off for deterministic bit-exact float
  models, custom neural/statistical predictors, custom arithmetic/rANS coders).

### Research Methodology & Time-Budget Discipline
You have a full compute budget (<BUDGET_SEC>). Push lossless compression as close to the true
Kolmogorov limit as possible while logging clean verified checkpoints over time:
1. Forensic Analysis (first 2-5 min): Inspect headers, magic bytes, file size, histograms,
   entropy, container formats, embedded streams, numerical lattices, and physical/structural laws.
2. Establish a Verified Floor Early: Within the first 5-15 minutes, verify a clean initial .kolm
   via verify.py.
3. Diagnostic Residual Breakdown: Measure exact compressed bytes by sub-stream, column, section,
   or residual, and attack the LARGEST remaining contributor next.
4. Verify Often & Respect the Clock: Call verify.py after EVERY meaningful improvement. Keep
   exploring as long as rem > 360 s. When rem <= 300 s, finalize and verify your smallest .kolm
   strictly within <BUDGET_SEC>.
\end{lstlisting}

\newpage
\section{\texttt{.kolm} Binary Format Specification}
\label{app:format}

\begin{figure}[H]
\centering
\begin{tikzpicture}[
  x=0.96cm,
  fld/.style={draw=black!55, minimum height=0.92cm, align=center, font=\scriptsize, inner sep=1.5pt},
  off/.style={font=\tiny\ttfamily, text=black!65, anchor=north},
]
\definecolor{cMagic}{HTML}{D6E4F0}
\definecolor{cMeta}{HTML}{E3EEF7}
\definecolor{cHash}{HTML}{FBE4D5}
\definecolor{cCode}{HTML}{D9EFE8}
\definecolor{cData}{HTML}{ECE6F5}

\draw[fill=cMagic, draw=black!55] (0.0, 0.0) rectangle (1.35, 0.90);
\node[font=\scriptsize, align=center] at (0.675, 0.45) {\texttt{magic}\\4\,B};
\draw[fill=cMeta, draw=black!55] (1.35, 0.0) rectangle (2.15, 0.90);
\node[font=\scriptsize, align=center] at (1.75, 0.45) {\texttt{ver}\\1\,B};
\draw[fill=cMeta, draw=black!55] (2.15, 0.0) rectangle (3.00, 0.90);
\node[font=\scriptsize, align=center] at (2.575, 0.45) {\texttt{flags}\\1\,B};
\draw[fill=cMeta, draw=black!55] (3.00, 0.0) rectangle (4.55, 0.90);
\node[font=\scriptsize, align=center] at (3.775, 0.45) {\texttt{orig\_len}\\8\,B (\texttt{u64})};
\draw[fill=cHash, draw=black!55] (4.55, 0.0) rectangle (7.45, 0.90);
\node[font=\scriptsize, align=center] at (6.00, 0.45) {\texttt{orig\_sha256}\\32\,B integrity hash};
\draw[fill=cMeta, draw=black!55] (7.45, 0.0) rectangle (8.90, 0.90);
\node[font=\scriptsize, align=center] at (8.175, 0.45) {\texttt{code\_len}\\4\,B (\texttt{u32})};
\draw[fill=cCode, draw=black!55] (8.90, 0.0) rectangle (11.15, 0.90);
\node[font=\scriptsize, align=center] at (10.025, 0.45) {Decoder $P$\\$L$ bytes};
\draw[fill=cData, draw=black!55] (11.15, 0.0) rectangle (13.60, 0.90);
\node[font=\scriptsize, align=center] at (12.375, 0.45) {Payload $D$\\remaining bytes};

\foreach \x/\t in {0.0/0, 1.35/4, 2.15/5, 3.00/6, 4.55/14, 7.45/46, 8.90/50, 11.15/{50+$L$}, 13.60/{$|A|$}} {
  \node[off] at (\x, -0.05) {\t};
}
\draw[decorate, decoration={brace, amplitude=3.5pt, mirror}, black!55] (0.0, -0.45) -- (8.88, -0.45) node[midway, below=3pt, font=\tiny\bfseries, text=black!75] {Fixed 50\,B little-endian header};
\end{tikzpicture}
\caption{Byte layout of the standard 50\,B \texttt{.kolm} archive container used throughout our main experiments.}
\label{fig:format}
\end{figure}
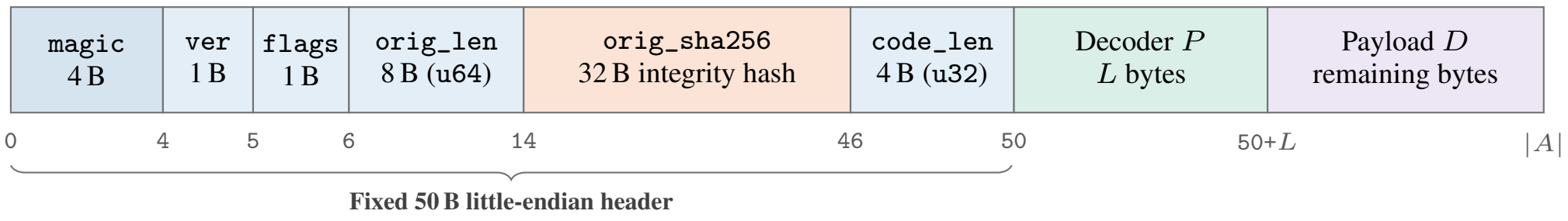

Every archive evaluated in the main paper uses the standard 50-byte little-endian \texttt{.kolm} archival container illustrated in Figure~\ref{fig:format}: \texttt{magic} (4\,B, ASCII \texttt{"KOLM"}), \texttt{version} (1\,B, \texttt{1}; identifies the pinned reference runtime $U$; see Appendix~\ref{app:env}), \texttt{flags} (1\,B, \texttt{0}), \texttt{orig\_len} (8\,B \texttt{uint64}), \texttt{orig\_sha256} (32\,B SHA-256 checksum of the original uncompressed bytes), and \texttt{code\_len} (4\,B \texttt{uint32}), followed immediately by \texttt{code} (\texttt{code\_len} bytes of UTF-8 Python) and \texttt{payload} (remaining bytes).
At decode time, the verifier extracts \texttt{code} into a private scratch directory, pipes \texttt{payload} into \texttt{stdin}, captures \texttt{stdout}, and verifies exact byte length and SHA-256 equality.

\section{A Compact Header Format}
\label{app:compact6b}

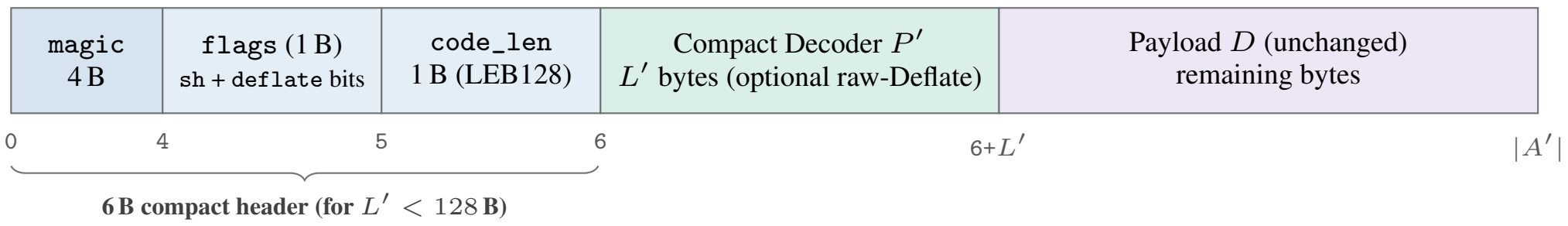
\begin{figure}[H]
\centering
\begin{tikzpicture}[
  x=0.96cm,
  off/.style={font=\tiny\ttfamily, text=black!65, anchor=north},
]
\definecolor{cMagic}{HTML}{D6E4F0}
\definecolor{cMeta}{HTML}{E3EEF7}
\definecolor{cCode}{HTML}{D9EFE8}
\definecolor{cData}{HTML}{ECE6F5}

\draw[fill=cMagic, draw=black!55] (0.0, 0.0) rectangle (1.35, 0.90);
\node[font=\scriptsize, align=center] at (0.675, 0.45) {\texttt{magic}\\4\,B};
\draw[fill=cMeta, draw=black!55] (1.35, 0.0) rectangle (3.30, 0.90);
\node[font=\scriptsize, align=center] at (2.325, 0.45) {\texttt{flags} (1\,B)\\\tiny \texttt{sh} + \texttt{deflate} bits};
\draw[fill=cMeta, draw=black!55] (3.30, 0.0) rectangle (5.25, 0.90);
\node[font=\scriptsize, align=center] at (4.275, 0.45) {\texttt{code\_len}\\1\,B (LEB128)};
\draw[fill=cCode, draw=black!55] (5.25, 0.0) rectangle (8.80, 0.90);
\node[font=\scriptsize, align=center] at (7.025, 0.45) {Compact Decoder $P'$\\$L'$ bytes (optional raw-Deflate)};
\draw[fill=cData, draw=black!55] (8.80, 0.0) rectangle (13.60, 0.90);
\node[font=\scriptsize, align=center] at (11.20, 0.45) {Payload $D$ (unchanged)\\remaining bytes};

\foreach \x/\t in {0.0/0, 1.35/4, 3.30/5, 5.25/6, 8.80/{6+$L'$}, 13.60/{$|A'|$}} {
  \node[off] at (\x, -0.05) {\t};
}
\draw[decorate, decoration={brace, amplitude=3.5pt, mirror}, black!55] (0.0, -0.45) -- (5.23, -0.45) node[midway, below=3pt, font=\tiny\bfseries, text=black!75] {6\,B compact header (for $L' < 128$\,B)};
\end{tikzpicture}
\caption{Byte layout of the compact 6\,B \texttt{.kolm} header format.}
\label{fig:format6b}
\end{figure}

Standard single-file compressors usually have short headers, which become meaningful for very short files.
For example, they do not include a 32\,B SHA-256 hash: the headers for \texttt{paq8px} and \texttt{zstd} are $\sim 13$\,B, and for \texttt{cmix} $\sim 10$\,B.
Figure~\ref{fig:format6b} illustrates a more compact 6\,B header format that omits the embedded SHA-256 checksum, uses bit~0 of \texttt{flags} to select \texttt{/bin/sh} execution for one-line shell wrappers, uses bit~1 to enable raw-Deflate compression of the code field, and encodes \texttt{code\_len} as an unsigned LEB128 varint (1\,B for wrappers $< 128$\,B).

Using this compact 6\,B header format saves 4{,}628\,B across all 49 real files ($\sim 2.1$\,KB from shorter headers and $\sim 2.5$\,KB from raw-Deflate compression of decoder code and \texttt{/bin/sh} wrappers, led by 289\,B on \texttt{illumina\_rnaseq.fastq}), makes one additional file (\texttt{cp.html}) a strict win (\CompactWins{} / 49 wins), and shrinks the remaining small-file overhead on \texttt{fields.c}, \texttt{grammar.lsp}, and \texttt{xargs.1} to $+7$ to $+26$\,B (Table~\ref{tab:compact6b}).

\begin{table}[H]
\centering
\caption{Comparison of the 50\,B full \texttt{.kolm} header and the compact 6\,B header format (Figure~\ref{fig:format6b}), shown for all 7 files where the 50\,B archive trailed the oracle.}
\label{tab:compact6b}
\scriptsize
\setlength{\tabcolsep}{4pt}
\begin{tabular}{lrrrrr}
\toprule
File & Oracle & 50\,B Full & $\Delta_{50\text{B}}$ & 6\,B Compact & $\Delta_{6\text{B}}$ \\
\midrule
\texttt{grammar.lsp} & 865 & 956 & +91\,B & 889 & +24\,B \\
\texttt{xargs.1} & 1,296 & 1,389 & +93\,B & 1,322 & +26\,B \\
\texttt{fields.c} & 2,023 & 2,097 & +74\,B & 2,030 & +7\,B \\
\texttt{cp.html} & 5,396 & 5,446 & +50\,B & 5,378 & \textminus 18\,B (\textbf{win}) \\
\texttt{webster} & 4,361,507 & 4,605,190 & +243,683\,B & 4,605,087 & +243,580\,B \\
\texttt{arxiv\_prose\_2026.txt} & 49,646 & 49,718 & +72\,B & 49,651 & +5\,B \\
\texttt{sdo\_aia\_2026\_12\_07.pgm} & 284,431 & 286,760 & +2,329\,B & 286,490 & +2,059\,B \\
\midrule
\textbf{All 49 Real Files} & \textbf{38,982,245} & \textbf{29,740,457} & \textbf{42/49 wins} & \textbf{29,735,829} & \textbf{43/49 wins} \\
Significant wins/ties/losses & - & 33/15/1 & - & 35/13/1 & \textbf{1 sig.\ loss} \\
\bottomrule
\end{tabular}
\end{table}

\newpage
\section{Decompression Runtime and Bubblewrap Verification}
\label{app:env}

Every final archive across all three models is independently audited outside the agent workspace inside a fresh Linux Bubblewrap container with zero host-filesystem visibility, zero network access, and \texttt{PATH=/tools:/usr/bin:/bin}, wrapped in \texttt{strace}:
\begin{lstlisting}
strace -f -s 256 -e trace=open,openat,openat2,execve,execveat,stat,lstat,newfstatat,statx,readlink,readlinkat,clone,clone3,fork,vfork \
  bwrap --unshare-net --ro-bind <minimal_rootfs> / --ro-bind <runtime_dir> /tools \
        --tmpfs /work --chdir /work python3 decode.py
\end{lstlisting}
The read-only \texttt{<minimal\_rootfs>} image contains only the listed runtime tools, basic POSIX utilities, Python, Ruby, and Perl standard libraries, GCC/G++ headers, and their required shared libraries, excluding \texttt{/usr/share} and third-party packages.
From these syscall traces across all audits, we verified that no decompressor opens system, header, library, or binary files as data (only standard runtime modules, dynamic libraries, compiler headers during compilation, and temporary files in \texttt{/work}).
Table~\ref{tab:tools} lists all 14 executables in the decompression runtime (44.1\,MB total).

\paragraph{Verification limits and determinism (\texttt{version = 1}).}
Every archive with header \texttt{version = 1} targets a pinned Linux x86-64 container containing Python 3 (standard library only), Ruby, Perl, GCC/G++, standard CLI compressors (\texttt{zstd}, \texttt{xz}, \texttt{bzip2}, \texttt{7z}, \texttt{ffmpeg}), and the 14 standalone executables in Table~\ref{tab:tools} (44.1\,MB total), with no additional external dictionaries, static priors, or pretrained weights.
All agents and Bubblewrap audits run on a 24-core x86-64 Linux host with 96\,GB RAM. Decoding enforces a 32\,GB single-process RAM cap, a 4\,h (14{,}400\,s) timeout, and exact byte-length and SHA-256 checks against \texttt{orig\_len} and \texttt{orig\_sha256}.
For simplicity in our experiments we pin a native Linux x86-64 container rather than targeting a portable deterministic runtime such as WebAssembly. The embedded 32\,B SHA-256 checksum prevents silent decoding errors on any mismatched environment.

\begin{table}[h]
\centering
\caption{Complete decompression runtime manifest (14 standalone public executables, 44.1\,MB total). \texttt{cmix} is a 186\,B launcher script invoking \texttt{cmix\_bin}. Note that we inadvertently included this same binary in the benchmark as \texttt{cmix\_x86\_64.elf}, but we verified that all decompressors on \texttt{cmix\_x86\_64.elf} decode bit-exactly with \texttt{cmix\_bin} removed from the runtime. \texttt{cbrunsli}/\texttt{dbrunsli} was included for lossless JPEG recompression, though none of the 50 top-level files is a standalone JPEG.}
\label{tab:tools}
\footnotesize
\begin{tabular}{lrlr}
\toprule
Binary & Size (B) & Binary & Size (B) \\
\midrule
\texttt{cbrunsli} & 4,862,288 & \texttt{GeDe3} & 90,008 \\
\texttt{cjxl} & 9,810,368 & \texttt{JARVIS3} & 94,312 \\
\texttt{cmix} & 186 & \texttt{jbig2} & 13,609,400 \\
\texttt{cmix\_bin} & 874,736 & \texttt{libnc.so} & 565,336 \\
\texttt{dbrunsli} & 4,034,800 & \texttt{nncp} & 448,320 \\
\texttt{djxl} & 6,394,072 & \texttt{paq8px} & 1,140,928 \\
\texttt{GeCo3} & 94,136 & \texttt{precomp} & 2,111,856 \\
\midrule
\multicolumn{3}{l}{\textbf{Total (14 executables)}} & \textbf{44,130,746} \\
\bottomrule
\end{tabular}
\end{table}

\newpage
\section{Reusable LLM-Free Domain Codecs on Unseen Files}
\label{app:reuse}

During compression, the agent typically writes an encoding script alongside the decoder to generate the payload.
To test whether synthesized codecs can amortize compression cost across a file family with \textbf{zero LLM calls at compression time}, we took three exemplar codecs (\texttt{kodim03.ppm}, \texttt{noaa\_slp\_2026.nc}, and \texttt{userdata1.parquet}) and applied them to unseen files from the same domains (Table~\ref{tab:reuse}).
Because our main runs targeted single files, the original scripts hardcoded file-specific constants (such as filenames).
We made small tweaks to each codec's scripts to make them runnable on new files, without changing the synthesized compression algorithm, and verified bit-exact SHA-256 reconstruction on each unseen file.
On 6 of 7 unseen files, the transferred LLM-free codecs beat \texttt{paq8px} by 17.5\% to 58.3\% (failing only on \texttt{kodim19.ppm}, which has rotated portrait orientation $512 \times 768$ vs.\ $768 \times 512$, illustrating an expected brittleness of single-exemplar synthesis).

\begin{table}[h]
\centering
\caption{Zero-shot generalization of synthesized standalone, LLM-free codecs to unseen files in the same domain (zero LLM calls at compression time).}
\label{tab:reuse}
\footnotesize
\setlength{\tabcolsep}{4pt}
\begin{tabular}{llrrrrr}
\toprule
Source Codec & Unseen Target File & Orig & Baseline & Transferred & $\Delta$ & Time \\
\midrule
\texttt{kodim03.ppm} & \texttt{kodim01.ppm} & 1.18\,MB & 308,385 & 254,436 & \textminus 17.5\% & 128\,s \\
\texttt{kodim03.ppm} & \texttt{kodim05.ppm} & 1.18\,MB & 327,793 & 243,071 & \textminus 25.9\% & 239\,s \\
\texttt{kodim03.ppm} & \texttt{kodim19.ppm} & 1.18\,MB & 284,809 & 421,569 & +48.0\% & 138\,s \\
\texttt{noaa\_slp\_2026.nc} & \texttt{air.sig995.2026.nc} & 4.66\,MB & 2,585,503 & 1,077,444 & \textminus 58.3\% & 9.7\,s \\
\texttt{userdata1.parquet} & \texttt{userdata2.parquet} & 112\,KB & 33,794 & 27,035 & \textminus 20.0\% & 27.6\,s \\
\texttt{userdata1.parquet} & \texttt{userdata3.parquet} & 113\,KB & 33,483 & 27,397 & \textminus 18.2\% & 17.1\,s \\
\texttt{userdata1.parquet} & \texttt{userdata4.parquet} & 113\,KB & 33,793 & 27,506 & \textminus 18.6\% & 17.3\,s \\
\bottomrule
\end{tabular}
\end{table}

\newpage
\section{Complete 50-File Three-Model Comparison}
\label{app:all50}

Table~\ref{tab:all50} gives exact verified byte counts for all 50 benchmark files across the oracle and all three evaluated models (50\,B full format).

\scriptsize
\setlength{\tabcolsep}{3.0pt}
\begin{longtable}{llrrrr}
\caption{Per-file compressed sizes (bytes, 50\,B full \texttt{.kolm} format) across the oracle and all three evaluated models (4\,h budget). Bold entries mark the smallest model per file.} \label{tab:all50} \\
\toprule
File & Dataset & Oracle (B) & Neon (B) & Hydrogen (B) & Flash-Lite (B) \\
\midrule
\endfirsthead
\multicolumn{6}{c}{\textit{(Continued from previous page)}} \\
\toprule
File & Dataset & Oracle (B) & Neon (B) & Hydrogen (B) & Flash-Lite (B) \\
\midrule
\endhead
\midrule \multicolumn{6}{r}{\textit{(Continued on next page)}} \\
\endfoot
\bottomrule
\endlastfoot
\texttt{grammar.lsp} & Canterbury & 865 & \textbf{956} & 978 & 1,111 \\
\texttt{xargs.1} & Canterbury & 1,296 & \textbf{1,389} & 1,399 & 1,514 \\
\texttt{fields.c} & Canterbury & 2,023 & \textbf{2,097} & 2,135 & 2,313 \\
\texttt{cp.html} & Canterbury & 5,396 & \textbf{5,446} & 5,471 & 5,855 \\
\texttt{sum} & Canterbury & 6,622 & 6,437 & \textbf{6,432} & 6,974 \\
\texttt{asyoulik.txt} & Canterbury & 31,394 & \textbf{31,152} & 31,606 & 31,901 \\
\texttt{alice29.txt} & Canterbury & 32,833 & 32,556 & \textbf{32,480} & 33,255 \\
\texttt{lcet10.txt} & Canterbury & 78,694 & 78,592 & \textbf{78,538} & 79,369 \\
\texttt{plrabn12.txt} & Canterbury & 116,534 & 116,414 & \textbf{116,294} & 139,016 \\
\texttt{ptt5} & Canterbury & 16,906 & \textbf{16,823} & 16,874 & 17,306 \\
\texttt{kennedy.xls} & Canterbury & 7,686 & \textbf{7,372} & 7,437 & 8,693 \\
\texttt{xml} & Silesia & 243,374 & \textbf{204,763} & 236,740 & 360,155 \\
\texttt{ooffice} & Silesia & 1,206,721 & \textbf{1,183,044} & 1,204,304 & 2,084,274 \\
\texttt{reymont} & Silesia & 692,806 & \textbf{485,816} & 500,417 & 1,054,741 \\
\texttt{sao} & Silesia & 3,719,439 & \textbf{1,852,689} & 1,979,068 & 4,414,391 \\
\texttt{x-ray} & Silesia & 3,498,692 & \textbf{3,414,987} & 3,426,684 & 3,851,219 \\
\texttt{mr} & Silesia & 1,748,396 & \textbf{1,260,632} & 1,368,031 & 2,321,388 \\
\texttt{osdb} & Silesia & 1,955,230 & \textbf{584} & 936 & 2,384,881 \\
\texttt{dickens} & Silesia & 1,856,803 & \textbf{1,788,433} & 1,873,288 & 2,280,445 \\
\texttt{samba} & Silesia & 1,578,323 & \textbf{1,536,752} & 2,767,184 & 3,593,623 \\
\texttt{nci} & Silesia & 768,440 & \textbf{196,465} & 261,455 & 1,449,469 \\
\texttt{webster} & Silesia & 4,361,507 & \textbf{4,605,190} & 5,685,327 & 6,529,126 \\
\texttt{mozilla} & Silesia & 6,306,575 & \textbf{5,362,054} & 5,967,320 & 11,828,985 \\
\texttt{geo} & Classic & 41,764 & 39,665 & \textbf{39,655} & 42,551 \\
\texttt{kodim03.ppm} & Classic & 196,701 & \textbf{149,168} & 193,413 & 197,873 \\
\texttt{E.coli} & Classic & 1,070,049 & \textbf{1,052,376} & 1,056,316 & 1,151,428 \\
\texttt{network\_capture.pcap} & Real-World & 48,590 & \textbf{20,315} & 21,716 & 52,741 \\
\texttt{userdata1.parquet} & Real-World & 33,898 & 27,581 & \textbf{26,891} & 47,239 \\
\texttt{cesium\_man.glb} & Real-World & 209,209 & \textbf{91,560} & 171,038 & 210,508 \\
\texttt{librispeech\_speech.wav} & Real-World & 224,900 & \textbf{223,878} & 224,971 & 226,791 \\
\texttt{nasa\_wfpc2.fits} & Real-World & 509,938 & \textbf{506,767} & 508,315 & 539,441 \\
\texttt{cmix\_x86\_64.elf} & Real-World & 199,066 & 189,028 & \textbf{187,933} & 334,025 \\
\texttt{illumina\_rnaseq.fastq} & Real-World & 61,503 & 61,471 & \textbf{61,084} & 90,146 \\
\texttt{chinook.sqlite} & Real-World & 90,355 & \textbf{54,487} & 56,009 & 90,932 \\
\texttt{netcdf\_air\_temp.nc} & Real-World & 2,172,995 & \textbf{1,309,047} & 1,495,022 & 2,902,630 \\
\texttt{arxiv\_prose\_2026.txt} & Post-2026 & 49,646 & \textbf{49,718} & 49,720 & 62,880 \\
\texttt{simple\_keyboard\_2026\_12.apk} & Post-2026 & 115,336 & \textbf{83,103} & 92,356 & 155,507 \\
\texttt{arxiv\_2612\_07950.tar} & Post-2026 & 64,576 & \textbf{58,573} & 59,782 & 65,806 \\
\texttt{osm\_monaco\_2026.pbf} & Post-2026 & 476,787 & 380,604 & \textbf{372,951} & 606,267 \\
\texttt{sdo\_aia\_2026\_12\_07.pgm} & Post-2026 & 284,431 & 286,760 & \textbf{284,814} & 284,895 \\
\texttt{nyc\_green\_2026\_09.parquet} & Post-2026 & 790,257 & \textbf{308,251} & 443,009 & 964,846 \\
\texttt{github\_events\_2026.jsonl} & Post-2026 & 111,147 & \textbf{107,395} & 108,974 & 158,063 \\
\texttt{arxiv\_2612\_12346\_2026.pdf} & Post-2026 & 536,329 & \textbf{194,107} & 222,670 & 539,490 \\
\texttt{wikimedia\_2026\_12\_08.ppm} & Post-2026 & 270,572 & 269,205 & \textbf{268,856} & 329,767 \\
\texttt{github\_code\_2026.tar} & Post-2026 & 177,277 & \textbf{172,728} & 248,525 & 254,771 \\
\texttt{swpc\_mag\_2026\_12.json} & Post-2026 & 157,272 & \textbf{83,705} & 83,992 & 116,961 \\
\texttt{usgs\_earthquakes\_2026.csv} & Post-2026 & 244,764 & 229,001 & \textbf{228,846} & 403,440 \\
\texttt{zsv\_dec2026\_x86\_64.elf} & Post-2026 & 630,120 & \textbf{535,568} & 753,972 & 632,055 \\
\texttt{noaa\_slp\_2026.nc} & Post-2026 & 1,978,208 & \textbf{1,065,753} & 1,170,473 & 3,309,148 \\
\texttt{random\_control\_256k.bin} & Control & 262,163 & \textbf{262,220} & 262,233 & 262,471 \\
\end{longtable}
\normalsize

\newpage
\section{Run-to-Run Variance}
\label{app:variance}

Table~\ref{tab:variance} reports exact verified archive sizes across $n = 3$ independent 4\,h Gemini 4 Neon runs on four Silesia files.

\begin{table}[H]
\centering
\caption{Run-to-run variance across $n = 3$ independent 4\,h Gemini 4 Neon sessions on four Silesia files (50\,B full format, strict $\le 14{,}400$\,s budget). Run~1 is the original run reported in Tables~\ref{tab:main} and~\ref{tab:all50}. Sample standard deviation (SD) uses $n - 1$.}
\label{tab:variance}
\begin{adjustbox}{max width=\textwidth}
\footnotesize
\setlength{\tabcolsep}{3.5pt}
\begin{tabular}{lrrrrrrc}
\toprule
File & Oracle (B) & Run 1 (B) & Run 2 (B) & Run 3 (B) & Mean $\pm$ SD (B) & $\Delta$ vs.\ Oracle & Wins \\
\midrule
\texttt{x-ray} & 3,498,692 & 3,414,987 & 3,422,829 & 3,410,626 & 3,416,147 $\pm$ 6,184 & \textminus 2.36\% $\pm$ 0.18\% & 3 / 3 \\
\texttt{xml} & 243,374 & 204,763 & 213,837 & 206,125 & 208,242 $\pm$ 4,893 & \textminus 14.44\% $\pm$ 2.01\% & 3 / 3 \\
\texttt{sao} & 3,719,439 & 1,852,689 & 1,854,722 & 1,854,704 & 1,854,038 $\pm$ 1,169 & \textminus 50.15\% $\pm$ 0.03\% & 3 / 3 \\
\texttt{osdb} & 1,955,230 & 584 & 629 & 600 & 604 $\pm$ 23 & \textminus 99.97\% $\pm$ 0.00\% & 3 / 3 \\
\midrule
\textbf{4-file total} & \textbf{9,416,735} & \textbf{5,473,023} & \textbf{5,492,017} & \textbf{5,472,055} & \textbf{5,479,032 $\pm$ 11,256} & \textbf{\textminus 41.82\% $\pm$ 0.12\%} & \textbf{12 / 12} \\
\bottomrule
\end{tabular}
\end{adjustbox}
\end{table}

\newpage
\section{Verbatim \texttt{osdb} Generator and Blind Synthetic Control}
\label{app:osdb}

\begin{lstlisting}[language=Ruby, basicstyle=\ttfamily\fontsize{6.8}{8.0}\selectfont, breakatwhitespace=false, numbers=left, numberstyle=\tiny, numbersep=4pt, xleftmargin=10pt, postbreak={\mbox{$\hookrightarrow$\ }}, caption={Verbatim 1{,}072\,B single-line Ruby program synthesized by our method (compressed to 482\,B inside the 584\,B \texttt{osdb} archive) that losslessly reproduces all 10{,}085{,}684 bytes of Silesia \texttt{osdb} in 7.8\,s inside Bubblewrap. The line is soft-wrapped for display (continuations marked with $\hookrightarrow$).}, label={lst:osdb}]
c=3;f=[639117015,117016095,116219365,882296301,987225906,470590167,216415422,1931722214,1036895974].map{|b|c+=1;e=100000.times.map{|a|c>7?a/1000:a};99999.times{|c|c=99999-c;a=b%(1+c);e[c],e[a]=e[a],e[c];b=7**5*b%(2**31-1)};e};g=->b,f,g=32,e=""{f.times{|c|c%5>0||b=7**5*b%(2**31-1);a=b>>1+c%5*6&63;e<<(a>62?g:a>51?a-4:a/2-a%2*32+97)};e};e="2$10001000.300001000010001000100001000100100100010$=0010100101010101/2011101111111121121222223343457".bytes.map{|a|c+=a-48};f.transpose.each{|a|c="".b<<99-(a[1]>0?1:0)-(a[3]>0?2:0)<<(a[6]<99?2:0)<<(a[1]>0?[a[1]+1].pack("i"):"")<<(a[3]>0?[(a[3]*999999999.0/99999).round+1].pack("i"):"")<<[a[7]+100,(a[4]*1e9/99).round-1e9/2,c=(a[8]*2e9/99).round-1e9].pack("iff")<<(b="#{c}0").size<<b<<(b=(Time.gm(1900)+(a[0]*36524+36523)/100000*86400).strftime("%-m/%-d/%Y")).size<<b<<(a[2]>0?g[(a[2]*1e9/99999).round*2+2,10,46]:"BENCHMARKS")<<(a[5]>0?g[(a[5]*1e9/99).round*2+2,20]:"THE+ASAP+BENCHMARKS+")<<(a[6]<99?e[a[6]]:"")<<(a[6]>0?g[a[6]*20+12,e[a[6]]]:"SILICON VALLEY");b=-c.size%4;$><<(b>2?"\1\0".b<<c.size<<c:"\3\0".b<<c.size<<b<<c<<"\0"*b)}
\end{lstlisting}

\paragraph{Blind synthetic control.}
Since the model might have recognized \texttt{osdb}, as additional verification we generated a fresh 9{,}684{,}072\,B CSV file (350{,}000 rows) using the C program below and ran a blind Gemini 4 Neon session on it:
\begin{lstlisting}[language=C, basicstyle=\ttfamily\fontsize{6.8}{7.8}\selectfont, numbers=left, numberstyle=\tiny, numbersep=4pt, xleftmargin=10pt]
#include <stdio.h>
#include <stdlib.h>

int main(void) {
  srand('Y' << 8 | 'L');
  printf("id,name,age,rand\n");
  for (int id = 1; id <= 350000; id++) {
    printf("%d,", id);
    for (int n = 3 + rand() % 8; n > 0; n--)
      putchar("LEVIATHNBCDFGJKMOPQRSUWXYZ"[rand() % 26]);
    printf(",%d", 18 + rand() % 80);
    printf(",%d\n", rand());
  }
}
\end{lstlisting}
In 21.3\,min, the agent recovered the exact seed, PRNG, and custom 26-letter alphabet directly from the file bytes, producing a verified 250\,B archive (50\,B header, 200\,B Python decoder below, 0\,B payload, 38{,}736$\times$ compression, 2.1\,s minimal-rootfs Bubblewrap decode):
\begin{lstlisting}[language=Python, basicstyle=\ttfamily\fontsize{6.8}{7.8}\selectfont, breakatwhitespace=false, numbers=left, numberstyle=\tiny, numbersep=4pt, xleftmargin=10pt, postbreak={\mbox{$\hookrightarrow$\ }}]
from ctypes import*
L=CDLL('')
L.srand(22860)
R=L.rand
print("id,name,age,rand")
i=0
while i<35e4:i+=1;print(i,"".join("LEVIATHNBCDFGJKMOPQRSUWXYZ"[R()%26]for _ in' '*(3+R()%8)),18+R()%80,R(),sep=",")
\end{lstlisting}

\newpage
\section{Full Oracle Baseline Specification}
\label{app:oracle}

Every baseline behind the oracle runs on Linux x86-64 hosts under fixed limits: $\le 32$\,GB single-process RAM and a 14{,}400\,s (4\,h) timeout cap.

\paragraph{Flag-selection rule.}
Rather than hand-picking a single preset per file, we sweep all strongest standard lossless compression flags supported by each codec up to our fixed RAM and time caps, treat every \texttt{(codec, flag)} configuration as an independent candidate compressor, and define the per-file oracle as the strict minimum compressed byte count across all valid candidates.
Below is the complete list of all 18 baseline codec families:

\begin{itemize}
  \item \textbf{\texttt{zstd}} \citep{collet2016zstd}: Fast modern LZ77 + Finite State Entropy (FSE/ANS) compressor. Run at maximum ultra compression (\texttt{-{}-ultra -22}).
  \item \textbf{\texttt{xz} (LZMA2)} \citep{pavlov1999lzma}: High-ratio LZ77 + range coder with large sliding dictionary. Run at maximum extreme preset (\texttt{-9e}).
  \item \textbf{\texttt{7z} PPMd} \citep{shkarin2002ppmd}: Order-32 Prediction by Partial Matching variant H, particularly strong on text and source code. Run at maximum order and high memory (\texttt{-m0=PPMd -mx=9 -mo=32 -mmem=256m} and \texttt{-mmem=1024m}).
  \item \textbf{\texttt{bzip2}} \citep{burrows1994block}: Burrows-Wheeler Transform (BWT) + Move-to-Front + Huffman coder. Run at maximum 900\,KB block size (\texttt{-9}).
  \item \textbf{\texttt{paq8px} (v217)} \citep{mahoney2005adaptive}: Leading general-purpose adaptive context-mixing compressor combining hundreds of domain-aware byte/bit models with logistic neural mixers and optional online LSTM prediction. We sweep levels \texttt{-7} through \texttt{-12} both without and with \texttt{-L} (LSTM), plus \texttt{-8LS}/\texttt{-9LS}/\texttt{-10LS}/\texttt{-12LS} (image-tuned) on images, \texttt{-8LB}/\texttt{-10LB} (brute-force container) on archives, and lower levels (\texttt{-1} to \texttt{-6}) whenever \texttt{-7} hits the time cap. We verify every archive with \texttt{paq8px -t}.
  \item \textbf{\texttt{cmix} (v21)} \citep{knoll2014cmix}: High-memory ($\sim 18$\,GB) context-mixing and neural-mixing compressor targeting maximum compression ratio. Run strictly in zero-dictionary mode (\texttt{-c}) to match our no-external-dictionary setting.
  \item \textbf{\texttt{nncp} (v3.3)} \citep{bellard2021nncp}: Pure online neural lossless compressor (Transformer/LSTM) trained from scratch on the input file with zero pretrained weights. Evaluated with \texttt{-p lstm} across all 50 files (plus \texttt{default} on selected small files) under the 4\,h cap.
  \item \textbf{\texttt{precomp}} \citep{schneider2006precomp}: Pre-compressor that detects and losslessly unpacks embedded Deflate/ZIP/Gzip/PNG/JPEG streams so an outer statistical codec can recompress them jointly. Run with maximum intense scan (\texttt{-intense0 -cn}) piped into \texttt{paq8px -8L}/\texttt{-10L}, \texttt{xz -9e}, and \texttt{7z} PPMd.
  \item \textbf{\texttt{cjxl} (JPEG XL)} \citep{alakuijala2019jpeg}: Modern lossless image compressor using modular MA-tree prediction and ANS entropy coding (plus lossless JPEG recompression). Run at maximum effort (\texttt{-e 9}, lossless distance 0) on all 8/16-bit images, and \texttt{-{}-lossless\_jpeg=1} on embedded JPEGs.
  \item \textbf{\texttt{JPEG-LS}} \citep{weinberger2000loco}: ISO standard low-complexity lossless image codec based on LOCO-I median edge detection and Golomb-Rice coding. Run in exact lossless mode on grayscale/medical/color images.
  \item \textbf{\texttt{FFV1}} \citep{niedermayer2021ffv1}: Archival lossless intra-frame image/video codec using multi-context range coding. Run at highest archival context/coder settings via \texttt{ffmpeg} on medical and raw images.
  \item \textbf{\texttt{JBIG2}} \citep{howard1998jbig2}: ISO standard bi-level image compressor using 2D template context arithmetic coding. Run in exact lossless generic-region mode on bi-level fax images (\texttt{ptt5}).
  \item \textbf{\texttt{JARVIS3}} \citep{sousa2024jarvis3}: State-of-the-art hybrid probabilistic/repeat-model genomic sequence compressor. Evaluated at maximum documented levels (\texttt{-l 36} and \texttt{-l 25}) on pure DNA sequence files (\texttt{E.coli}).
  \item \textbf{\texttt{GeCo3}} \citep{silva2020geco3}: Neural-mixed context model compressor specialized for DNA sequences. Evaluated at top preset levels (\texttt{-l 15}, \texttt{-l 16}, and \texttt{-l 5}) on pure DNA sequence files (\texttt{E.coli}).
  \item \textbf{\texttt{FLAC}} \citep{vanbeurden2024flac}: Free Lossless Audio Codec using linear predictive coding (LPC) and Rice coding. Run at maximum compression (\texttt{-12} with exhaustive LPC search) on PCM audio.
  \item \textbf{\texttt{WavPack}} \citep{bryant1998wavpack}: Lossless audio compressor using adaptive decorrelation and range coding. Run at maximum extra-high setting (\texttt{-8}) on PCM audio.
  \item \textbf{\texttt{TTA}}: True Audio (\texttt{TTA}), evaluated at highest lossless settings via \texttt{ffmpeg} on PCM speech audio (\texttt{librispeech\_speech.wav}).
  \item \textbf{\texttt{ALAC}}: Apple Lossless Audio Codec (\texttt{ALAC}), evaluated at highest lossless settings via \texttt{ffmpeg} on PCM speech audio (\texttt{librispeech\_speech.wav}).
\end{itemize}

\newpage
\section{Complete Per-File, Per-Codec Comparison (4-Hour Cap)}
\label{app:fullmatrix}
\begin{table}[H]
\vspace{-6pt}
\centering
\caption{\footnotesize Complete per-file, per-codec compressed sizes (bytes) across all 50 benchmark files under the 4-hour cap (Ours: Gemini 4 Neon 4\,h, 50\,B full \texttt{.kolm} header). Bold marks the smallest size in each row, \textit{time out} denotes exceeding the 4\,h cap, and N/A denotes files not supported losslessly by that codec (for \texttt{precomp}, files without supported embedded streams such as uncompressed PDF, NetCDF-3, or Snappy Parquet, and for Domain, formats such as float32 FITS or FASTQ). Superscripts in \texttt{paq8px} show the highest effort level completing within 4\,h (size is the minimum across all completed levels). Domain superscripts: \textsuperscript{c}\texttt{cjxl}, \textsuperscript{l}\texttt{JPEG-LS}, \textsuperscript{b}\texttt{JBIG2}, \textsuperscript{j}\texttt{JARVIS3}, \textsuperscript{t}\texttt{TTA}.}
\label{tab:fullmatrix}
\vspace{-2pt}
\begin{adjustbox}{max width=\textwidth}
\fontsize{7.5}{9.6}\selectfont
\renewcommand{\arraystretch}{1.02}
\setlength{\aboverulesep}{1.8pt}
\setlength{\belowrulesep}{1.8pt}
\setlength{\tabcolsep}{2.4pt}
\rowcolors{2}{black!3}{white}
\begin{tabular}{lrrrrrrrrrrr}
\toprule
\rowcolor{white}File & Orig & \texttt{bzip2} & \texttt{zstd} & \texttt{xz} & \texttt{7z} & \texttt{paq8px} & \texttt{cmix} & \texttt{precomp} & \texttt{nncp} & Domain & \textbf{Ours} \\
\midrule
\texttt{grammar.lsp} & 3,721 & 1,283 & 1,215 & 1,300 & 1,342 & \textbf{865}\textsuperscript{\tiny 12L} & 874 & N/A & 2,425 & N/A & 956 \\
\texttt{xargs.1} & 4,227 & 1,762 & 1,728 & 1,820 & 1,664 & \textbf{1,296}\textsuperscript{\tiny 12L} & 1,327 & N/A & 3,214 & N/A & 1,389 \\
\texttt{fields.c} & 11,150 & 3,039 & 3,019 & 3,040 & 3,118 & \textbf{2,023}\textsuperscript{\tiny 12L} & 2,086 & N/A & 5,047 & N/A & 2,097 \\
\texttt{cp.html} & 24,603 & 7,624 & 7,717 & 7,660 & 7,515 & \textbf{5,396}\textsuperscript{\tiny 12L} & 5,479 & N/A & 9,604 & N/A & 5,446 \\
\texttt{sum} & 38,240 & 12,909 & 11,105 & 9,508 & 12,352 & 6,622\textsuperscript{\tiny 12L} & 6,966 & N/A & 14,820 & N/A & \textbf{6,437} \\
\texttt{asyoulik.txt} & 125,179 & 39,569 & 45,141 & 44,600 & 38,450 & 31,394\textsuperscript{\tiny 12L} & 31,664 & N/A & 41,483 & N/A & \textbf{31,152} \\
\texttt{alice29.txt} & 152,089 & 43,202 & 49,215 & 48,536 & 38,972 & 32,833\textsuperscript{\tiny 12L} & 33,356 & N/A & 45,427 & N/A & \textbf{32,556} \\
\texttt{lcet10.txt} & 426,754 & 107,706 & 121,340 & 119,496 & 102,519 & 78,694\textsuperscript{\tiny 12L} & 79,536 & N/A & 108,894 & N/A & \textbf{78,592} \\
\texttt{plrabn12.txt} & 481,861 & 145,577 & 167,442 & 165,464 & 138,576 & 116,534\textsuperscript{\tiny 12L} & 116,907 & N/A & 141,455 & N/A & \textbf{116,414} \\
\texttt{ptt5} & 513,216 & 49,759 & 43,541 & 39,860 & 48,463 & 16,906\textsuperscript{\tiny 12L} & 21,489 & N/A & 48,488 & 25,378\textsuperscript{b} & \textbf{16,823} \\
\texttt{kennedy.xls} & 1,029,744 & 130,280 & 64,818 & 51,876 & 182,254 & 7,686\textsuperscript{\tiny 12L} & 7,937 & N/A & 34,840 & N/A & \textbf{7,372} \\
\midrule
\texttt{xml} & 5,345,280 & 441,186 & 451,664 & 434,900 & 359,764 & 244,895\textsuperscript{\tiny 12L} & 243,374 & N/A & 404,617 & N/A & \textbf{204,763} \\
\texttt{ooffice} & 6,152,192 & 2,862,526 & 2,595,256 & 2,427,232 & 2,496,139 & 1,206,721\textsuperscript{\tiny 12L} & 1,219,018 & N/A & 1,861,881 & N/A & \textbf{1,183,044} \\
\texttt{reymont} & 6,627,202 & 1,246,230 & 1,348,522 & 1,315,600 & 1,054,299 & 692,806\textsuperscript{\tiny 12L} & \textit{time out} & N/A & 798,166 & N/A & \textbf{485,816} \\
\texttt{sao} & 7,251,944 & 4,940,524 & 5,000,576 & 4,425,672 & 4,783,825 & 3,719,439\textsuperscript{\tiny 12L} & \textit{time out} & N/A & 3,989,229 & N/A & \textbf{1,852,689} \\
\texttt{x-ray} & 8,474,240 & 4,051,112 & 5,129,828 & 4,491,264 & 3,850,893 & 3,498,692\textsuperscript{\tiny 12L} & \textit{time out} & N/A & 3,548,929 & 3,802,110\textsuperscript{l} & \textbf{3,414,987} \\
\texttt{mr} & 9,970,564 & 2,441,280 & 3,102,402 & 2,751,900 & 2,320,767 & 1,748,396\textsuperscript{\tiny 12L} & \textit{time out} & N/A & 1,906,694 & 1,783,374\textsuperscript{c} & \textbf{1,260,632} \\
\texttt{osdb} & 10,085,684 & 2,802,792 & 3,100,124 & 2,844,564 & 2,384,175 & 1,955,230\textsuperscript{\tiny 12L} & \textit{time out} & N/A & 2,076,613 & N/A & \textbf{584} \\
\texttt{dickens} & 10,192,446 & 2,799,520 & 2,849,068 & 2,831,220 & 2,280,125 & 1,856,803\textsuperscript{\tiny 12L} & \textit{time out} & N/A & 2,120,831 & N/A & \textbf{1,788,433} \\
\texttt{samba} & 21,606,400 & 4,549,759 & 3,866,386 & 3,739,532 & 3,795,108 & 1,578,323\textsuperscript{\tiny 12L} & \textit{time out} & 1,609,323 & \textit{time out} & N/A & \textbf{1,536,752} \\
\texttt{nci} & 33,553,445 & 1,812,734 & 1,579,587 & 1,449,280 & 1,452,852 & 768,440\textsuperscript{\tiny 12L} & \textit{time out} & N/A & \textit{time out} & N/A & \textbf{196,465} \\
\texttt{webster} & 41,458,703 & 8,644,714 & 8,431,645 & 8,368,680 & 6,528,811 & \textbf{4,361,507}\textsuperscript{\tiny 12L} & \textit{time out} & N/A & \textit{time out} & N/A & 4,605,190 \\
\texttt{mozilla} & 51,220,480 & 17,914,392 & 14,914,120 & 13,376,248 & 15,838,683 & 6,306,575\textsuperscript{\tiny 12} & \textit{time out} & 11,827,812 & \textit{time out} & N/A & \textbf{5,362,054} \\
\midrule
\texttt{geo} & 102,400 & 56,921 & 63,055 & 53,176 & 55,689 & 41,764\textsuperscript{\tiny 12L} & 42,661 & N/A & 49,397 & N/A & \textbf{39,665} \\
\texttt{kodim03.ppm} & 1,179,663 & 426,312 & 483,292 & 453,752 & 429,135 & 196,701\textsuperscript{\tiny 12LS} & 208,213 & N/A & 363,099 & 328,117\textsuperscript{c} & \textbf{149,168} \\
\texttt{E.coli} & 4,638,690 & 1,251,004 & 1,151,119 & 1,186,180 & 1,197,298 & 1,070,049\textsuperscript{\tiny 12L} & 1,086,354 & N/A & 1,096,425 & 1,085,264\textsuperscript{j} & \textbf{1,052,376} \\
\midrule
\texttt{network\_capture.pcap} & 71,888 & 55,765 & 52,537 & 52,608 & 54,095 & 50,289\textsuperscript{\tiny 12L} & 50,507 & 48,590 & 55,522 & N/A & \textbf{20,315} \\
\texttt{userdata1.parquet} & 113,629 & 52,415 & 50,692 & 47,080 & 48,392 & 33,898\textsuperscript{\tiny 12L} & 34,553 & N/A & 46,976 & N/A & \textbf{27,581} \\
\texttt{cesium\_man.glb} & 438,044 & 307,877 & 274,996 & 257,464 & 285,903 & 229,198\textsuperscript{\tiny 12L} & 231,549 & 209,209 & 279,000 & N/A & \textbf{91,560} \\
\texttt{librispeech\_speech.wav} & 450,798 & 294,244 & 338,238 & 301,096 & 277,490 & 224,900\textsuperscript{\tiny 12L} & 233,902 & N/A & 256,789 & 239,784\textsuperscript{t} & \textbf{223,878} \\
\texttt{nasa\_wfpc2.fits} & 699,840 & 612,723 & 592,564 & 584,496 & 593,384 & 509,938\textsuperscript{\tiny 12LS} & 510,582 & N/A & 521,778 & N/A & \textbf{506,767} \\
\texttt{cmix\_x86\_64.elf} & 874,736 & 405,646 & 359,760 & 334,164 & 333,709 & 199,066\textsuperscript{\tiny 12L} & 207,400 & N/A & 301,305 & N/A & \textbf{189,028} \\
\texttt{illumina\_rnaseq.fastq} & 1,000,174 & 106,844 & 111,176 & 103,280 & 100,664 & 61,503\textsuperscript{\tiny 12L} & 61,784 & N/A & 124,518 & N/A & \textbf{61,471} \\
\texttt{chinook.sqlite} & 1,007,616 & 355,063 & 301,088 & 221,332 & 318,513 & 90,355\textsuperscript{\tiny 12L} & 92,693 & N/A & 179,098 & N/A & \textbf{54,487} \\
\texttt{netcdf\_air\_temp.nc} & 7,751,328 & 3,031,544 & 4,023,423 & 3,699,996 & 2,902,285 & 2,172,995\textsuperscript{\tiny 12L} & \textit{time out} & N/A & 2,262,332 & N/A & \textbf{1,309,047} \\
\midrule
\texttt{arxiv\_prose\_2026.txt} & 255,048 & 67,807 & 72,305 & 71,144 & 62,221 & \textbf{49,646}\textsuperscript{\tiny 12L} & 49,730 & N/A & 72,821 & N/A & 49,718 \\
\texttt{simple\_keyboard\_2026\_12.apk} & 629,103 & 429,537 & 390,170 & 382,836 & 411,127 & 153,885\textsuperscript{\tiny 12L} & 347,800 & 115,336 & 406,556 & N/A & \textbf{83,103} \\
\texttt{arxiv\_2612\_07950.tar} & 706,560 & 112,732 & 109,550 & 105,400 & 99,488 & 64,576\textsuperscript{\tiny 12L} & 64,930 & N/A & 115,981 & N/A & \textbf{58,573} \\
\texttt{osm\_monaco\_2026.pbf} & 710,157 & 713,187 & 710,188 & 710,252 & 729,775 & 476,787\textsuperscript{\tiny 12L} & 708,079 & 477,168 & 711,453 & N/A & \textbf{380,604} \\
\texttt{sdo\_aia\_2026\_12\_07.pgm} & 1,048,593 & 410,266 & 491,221 & 456,684 & 385,422 & \textbf{284,431}\textsuperscript{\tiny 12LS} & 288,648 & N/A & 365,204 & 305,081\textsuperscript{c} & 286,760 \\
\texttt{nyc\_green\_2026\_09.parquet} & 1,161,701 & 1,089,158 & 1,022,688 & 970,388 & 1,042,004 & 791,297\textsuperscript{\tiny 12L} & 792,426 & 790,257 & 853,314 & N/A & \textbf{308,251} \\
\texttt{github\_events\_2026.jsonl} & 1,163,967 & 201,960 & 189,832 & 183,848 & 167,321 & 111,520\textsuperscript{\tiny 12L} & 111,147 & N/A & 191,142 & N/A & \textbf{107,395} \\
\texttt{arxiv\_2612\_12346\_2026.pdf} & 1,259,785 & 1,039,322 & 972,468 & 977,660 & 994,629 & 536,329\textsuperscript{\tiny 12L} & 956,472 & 540,846 & 1,048,278 & N/A & \textbf{194,107} \\
\texttt{wikimedia\_2026\_12\_08.ppm} & 1,286,760 & 606,365 & 761,486 & 708,116 & 592,834 & 270,572\textsuperscript{\tiny 12LS} & 281,557 & N/A & 489,597 & 329,237\textsuperscript{c} & \textbf{269,205} \\
\texttt{github\_code\_2026.tar} & 1,607,680 & 305,544 & 309,358 & 304,184 & 263,321 & 178,528\textsuperscript{\tiny 12L} & 177,277 & N/A & 272,902 & N/A & \textbf{172,728} \\
\texttt{swpc\_mag\_2026\_12.json} & 1,832,341 & 274,143 & 288,822 & 271,216 & 245,238 & 160,018\textsuperscript{\tiny 12L} & 157,272 & N/A & 223,056 & N/A & \textbf{83,705} \\
\texttt{usgs\_earthquakes\_2026.csv} & 2,012,362 & 435,938 & 491,971 & 454,848 & 403,254 & 244,764\textsuperscript{\tiny 12L} & 246,118 & N/A & 305,696 & N/A & \textbf{229,001} \\
\texttt{zsv\_dec2026\_x86\_64.elf} & 3,090,096 & 1,280,798 & 1,177,892 & 1,095,684 & 1,039,271 & 630,120\textsuperscript{\tiny 12L} & 639,517 & N/A & 896,702 & N/A & \textbf{535,568} \\
\texttt{noaa\_slp\_2026.nc} & 4,060,355 & 3,998,087 & 3,976,757 & 3,995,056 & 4,003,781 & 1,978,208\textsuperscript{\tiny 12L} & 3,829,396 & 1,981,208 & 3,865,072 & N/A & \textbf{1,065,753} \\
\midrule
\texttt{random\_control\_256k.bin} & 262,144 & 263,725 & \textbf{262,163} & 262,216 & 269,766 & 262,217\textsuperscript{\tiny 12L} & 262,193 & N/A & 263,461 & N/A & 262,220 \\
\bottomrule
\end{tabular}
\end{adjustbox}
\end{table}

\newpage
\section{Summary of Synthesized Neon Decompressors}
\label{app:strategies}
\begin{table}[H]
\vspace{-4pt}
\centering
\caption{Agent-generated summaries of the core techniques used by each Neon decompressor across all 50 benchmark files. Any weights, tables, or dictionaries are stored in-archive or fit online.}
\label{tab:strategies}
\fontsize{6.8}{8.0}\selectfont
\renewcommand{\arraystretch}{1.02}
\setlength{\aboverulesep}{1.5pt}
\setlength{\belowrulesep}{1.5pt}
\setlength{\tabcolsep}{4.0pt}
\rowcolors{2}{black!3}{white}
\begin{tabular}{ll}
\toprule
\rowcolor{white}File & Core Synthesized Decompressor Strategy \\
\midrule
\texttt{grammar.lsp} & 4-byte symbol remapping (\texttt{tr}) + \texttt{paq8px} \\
\texttt{xargs.1} & Exact-DP \texttt{fmt -sw77} line unwrapping + \texttt{paq8px} \\
\texttt{fields.c} & Punctuation/whitespace remapping and reordering + \texttt{paq8px} \\
\texttt{cp.html} & Uppercase folding + single-cut rotation + \texttt{paq8px} \\
\texttt{sum} & ELF symtab/hash merge, CALL absolutizing, STABS delta + \texttt{paq8px} \\
\texttt{asyoulik.txt} & Play-structure norm.\ + in-archive 128-word remap + \texttt{paq8px} \\
\texttt{alice29.txt} & Line unwrap, quote/dash norm., in-archive 128-class WRT + \texttt{paq8px} \\
\texttt{lcet10.txt} & Width-73 line unwrap, CRLF strip, delta indent/wrap exceptions + \texttt{paq8px} \\
\texttt{plrabn12.txt} & CRLF strip, verse decap., in-archive 128-word SVD WRT + \texttt{paq8px} \\
\texttt{ptt5} & Fax margin crop + 2-column 50-row band reorder + \texttt{paq8px} \\
\texttt{kennedy.xls} & BIFF2 unpack, 29-column ordering, compact table remap + \texttt{paq8px} \\
\midrule
\texttt{xml} & Tar strip, TPC-D LCG, baseball-physics RC, XMLSpec/AST + parallel \texttt{paq8px} \\
\texttt{ooffice} & PE32 \texttt{.text}/\texttt{.rdata}/\texttt{.data} ILT dedup and pointer swaps + \texttt{paq8px} \\
\texttt{reymont} & PDF/Type-1 regen., Polish prose (\texttt{paq8px}), Knuth-Plass/TJ range coder \\
\texttt{sao} & Exact FP lattice + 5 in-archive sparse QAT MLPs + online Adam + sky KDE in C \\
\texttt{x-ray} & QTBT phase-aware MRP + RD-Babai lattice quant.\ + Student-$t$ AC in C \\
\texttt{mr} & Axial-R9 IRLS + EDP/MRP + in-archive int7 ConvNeXt + 3D refiners in C \\
\texttt{osdb} & Single-line Ruby Park-Miller LCG + Fisher-Yates generator (9 recovered seeds) \\
\texttt{dickens} & Line-wrap inversion, Gutenberg split, book TSP, typography unification \\
\texttt{samba} & 1989 \texttt{ppmtogif} LZW inversion, in-archive Unicode/CJK and \texttt{mkproto.awk} synth., PDF/SGML \\
\texttt{nci} & Zero-byte SMILES, 2D layout/H valence laws + C++ CM arithmetic coder + \texttt{paq8px} \\
\texttt{webster} & Per-part Gutenberg line unwrap, C++ stress-mark coder, 7-bit tag remap \\
\texttt{mozilla} & Alpha ECOFF 5\,B ISA pack, \texttt{.hash}/\texttt{.msym} elim., JAR/GIF/JXL + \texttt{paq8px} \\
\midrule
\texttt{geo} & Bilinear SNR + RLS/BMA + Beta-$t$-GAS seismic predictor in C \\
\texttt{kodim03.ppm} & Exact \texttt{hpcdtoppm} PhotoYCC 4:2:0 inversion + transposed chroma/luma \\
\texttt{E.coli} & Online 7-state DNA HMM + repeat/indel copy experts + log-linear mixer in C \\
\midrule
\texttt{network\_capture.pcap} & PCAP delta/checksum strip, TCP seq/ack, HTTP-to-text + \texttt{paq8px} \\
\texttt{userdata1.parquet} & Parquet unpack + cross-column field laws + arithmetic coder + \texttt{paq8px} \\
\texttt{cesium\_man.glb} & Catmull-Clark 3D mesh/UV + Hermite anim.\ + Ridge YCbCr JPEG C coder \\
\texttt{librispeech\_speech.wav} & 16-predictor pitch/MA audio model + Exp-Golomb/C + \texttt{paq8px} \\
\texttt{nasa\_wfpc2.fits} & Cross-chip WFPC2 clocking model + mixture CDF + IEEE-754 low-bit model \\
\texttt{cmix\_x86\_64.elf} & C x86-64 ModR/M+SIB disasm., RIP/jump absolutizing, ELF dedup + \texttt{paq8px} \\
\texttt{illumina\_rnaseq.fastq} & Base-span IDs + byte-mapped DNA + \texttt{N}-stripped quality + parallel \texttt{paq8px} \\
\texttt{chinook.sqlite} & SQLite schema/FK skeleton + C BMA coder + UTF-8 text (\texttt{paq8px}) \\
\texttt{netcdf\_air\_temp.nc} & T62 spherical-harmonic denoiser + diurnal Cholesky + Student-$t$ coder \\
\midrule
\texttt{arxiv\_prose\_2026.txt} & Minimal wrapper + \texttt{paq8px} (online LSTM) \\
\texttt{simple\_keyboard\_2026\_12.apk} & Exact APK/Deflate unpack, ARSC/AXML/Dalvik split + parallel \texttt{paq8px} \\
\texttt{arxiv\_2612\_07950.tar} & Custom PGF/TrueType codec + topic-paired prose and code (\texttt{paq8px}) \\
\texttt{osm\_monaco\_2026.pbf} & Interleaved way-graph, 3-shear coordinates, LZ relations + \texttt{paq8px} \\
\texttt{sdo\_aia\_2026\_12\_07.pgm} & Edge/NLM predictors + 2-model online FP32 ensemble + rANS in C \\
\texttt{nyc\_green\_2026\_09.parquet} & In-archive MDS/gravity zone model + Student-$t$ trip and fare/tip C coder \\
\texttt{github\_events\_2026.jsonl} & Schema/URL/\texttt{node\_id} derivation + TSP text ordering + Jeffreys AC \\
\texttt{arxiv\_2612\_12346\_2026.pdf} & PDF/Type 1/3 unpack, typography/Matplotlib tick models + \texttt{paq8px} \\
\texttt{wikimedia\_2026\_12\_08.ppm} & Reversible $(G, G{-}R{+}36, G{-}B{+}20)$ color transform + \texttt{paq8px} \\
\texttt{github\_code\_2026.tar} & Tar unpack, TSP order, Python indent stack, in-archive \texttt{cmix} dict \\
\texttt{swpc\_mag\_2026\_12.json} & Online Vector IRLS + Fisher MLE volatility + float ULP + \texttt{paq8px} \\
\texttt{usgs\_earthquakes\_2026.csv} & 2D quadtree lat/lon + in-archive WGS84 stations + radix-10 C range coder \\
\texttt{zsv\_dec2026\_x86\_64.elf} & x86-64 \texttt{exeModel}-synced transform, CFG softmax AC, \texttt{.eh\_frame} synth.\ + \texttt{paq8px} \\
\texttt{noaa\_slp\_2026.nc} & HDF5/zlib unpack, diurnal anomaly, 118-tap IRLS, MRF Student-$t$ AC \\
\midrule
\texttt{random\_control\_256k.bin} & Raw passthrough via POSIX \texttt{cat} (26\,B decoder) \\
\bottomrule
\end{tabular}
\end{table}

\newpage
\section{Benchmark Provenance, Source URLs, and Checksums}
\label{app:provenance}

Table~\ref{tab:provenance} lists the exact source URLs and deterministic preprocessing steps for all 50 benchmark files described in Section~\ref{sec:benchmark}.
All benchmark files are publicly accessible from the URLs below under their respective licenses (including Public Domain, MIT, Apache 2.0, GPLv3, CC BY 4.0, ODbL 1.0 \copyright{} OpenStreetMap contributors, and standard arXiv and academic benchmark terms).

\scriptsize
\renewcommand{\arraystretch}{0.90}
\setlength{\tabcolsep}{3.0pt}
\begin{longtable}{>{\ttfamily\raggedright\arraybackslash}p{3.55cm}p{1.20cm}>{\raggedright\arraybackslash}p{8.55cm}}
\caption{Exact provenance and source URLs for all 50 benchmark files.} \label{tab:provenance} \\
\toprule
\normalfont File / Corpus & Dataset & Source URL and Preprocessing Notes \\
\midrule
\endfirsthead
\multicolumn{3}{c}{\textit{(Continued from previous page)}} \\
\toprule
\normalfont File / Corpus & Dataset & Source URL and Preprocessing Notes \\
\midrule
\endhead
\midrule \multicolumn{3}{r}{\textit{(Continued on next page)}} \\
\endfoot
\bottomrule
\endlastfoot
Canterbury (all 11) & Canterbury & Official complete Canterbury Corpus: \url{https://corpus.canterbury.ac.nz/resources/cantrbry.tar.gz} \\
Silesia (all 12) & Silesia & Official complete Silesia Corpus: \url{https://sun.aei.polsl.pl/~sdeor/corpus/silesia.zip} (mirror: \url{https://github.com/MiloszKrajewski/SilesiaCorpus}) \\
\midrule
geo & Classic & Official Calgary Corpus: \url{https://corpus.canterbury.ac.nz/resources/calgary.tar.gz} \\
E.coli & Classic & Official Canterbury Large Corpus: \url{https://corpus.canterbury.ac.nz/resources/large.tar.gz} \\
kodim03.ppm & Classic & Kodak Lossless True Color Image Suite (\url{http://r0k.us/graphics/kodak/kodak/kodim03.png}), decoded losslessly to 24-bit P6 PPM. \\
\midrule
netcdf\_air\_temp.nc & Real-World & \url{https://raw.githubusercontent.com/pydata/xarray-data/master/air_temperature.nc} \\
chinook.sqlite & Real-World & \url{https://raw.githubusercontent.com/lerocha/chinook-database/master/ChinookDatabase/DataSources/Chinook_Sqlite.sqlite} \\
nasa\_wfpc2.fits & Real-World & \url{https://fits.gsfc.nasa.gov/samples/WFPC2u5780205r_c0fx.fits} \\
userdata1.parquet & Real-World & \url{https://raw.githubusercontent.com/duckdb/duckdb/main/data/parquet-testing/userdata1.parquet} \\
cesium\_man.glb & Real-World & \url{https://raw.githubusercontent.com/KhronosGroup/glTF-Sample-Assets/main/Models/CesiumMan/glTF-Binary/CesiumMan.glb} \\
network\_capture.pcap & Real-World & \url{https://raw.githubusercontent.com/appneta/tcpreplay/master/test/test.pcap} \\
illumina\_rnaseq.fastq & Real-World & \url{https://raw.githubusercontent.com/nf-core/test-datasets/rnaseq/testdata/GSE110004/SRR6357070_1.fastq.gz} (decompressed; first complete 4-line records $\approx 1.0$\,MB). \\
librispeech\_speech.wav & Real-World & LibriSpeech ASR Corpus (\url{https://www.openslr.org/12}, utterance \texttt{103-1240-0000}), decoded to 16-bit mono 16\,kHz PCM WAV. \\
cmix\_x86\_64.elf & Real-World & Locally compiled stripped x86-64 Linux ELF binary built from \url{https://github.com/byronknoll/cmix}. \\
\midrule
usgs\_earthquakes\_2026.csv & Post-2026 & Live 30-day feed captured Dec 7, 2026: \url{https://earthquake.usgs.gov/earthquakes/feed/v1.0/summary/all_month.csv} \\
noaa\_slp\_2026.nc & Post-2026 & Live 2026 NCEP reanalysis sea-level pressure captured Dec 8, 2026: \url{https://downloads.psl.noaa.gov/Datasets/ncep.reanalysis/surface/slp.2026.nc} \\
nyc\_green\_2026\_09.parquet & Post-2026 & NYC TLC Sept 2026 green taxi release captured Dec 8, 2026: \url{https://d37ci6vzurychx.cloudfront.net/trip-data/green_tripdata_2026-09.parquet} \\
osm\_monaco\_2026.pbf & Post-2026 & Geofabrik Dec 8, 2026 OpenStreetMap extract: \url{https://download.geofabrik.de/europe/monaco-latest.osm.pbf} \\
swpc\_mag\_2026\_12.json & Post-2026 & Live NOAA SWPC 7-day GOES magnetometer feed captured Dec 8, 2026: \url{https://services.swpc.noaa.gov/json/goes/primary/magnetometers-7-day.json} \\
wikimedia\_2026\_12\_08.ppm & Post-2026 & First recent PNG (300\,KB-2\,MB, width $\ge 400$) from Wikimedia Commons newest-uploads API (\url{https://commons.wikimedia.org/w/api.php?action=query&list=allimages&aisort=timestamp&aidir=descending}) on Dec 8, 2026 (\texttt{05:35:35Z}), decoded to P6 PPM. \\
sdo\_aia\_2026\_12\_07.pgm & Post-2026 & First image listed in Stanford JSOC NASA SDO AIA 171\,\AA{} directory for Dec 7, 2026: \url{https://jsoc1.stanford.edu/data/aia/images/2026/12/07/171/2026_12_07__00_00_21_348__SDO_AIA_AIA_171.jp2}, decoded to 8-bit PGM. \\
github\_events\_2026.jsonl & Post-2026 & Live public GitHub events API pages 1-3 captured Dec 7, 2026: \url{https://api.github.com/events?per_page=100&page=1..3} \\
github\_code\_2026.tar & Post-2026 & Text source files tarred from Nov 2026 repository: \url{https://api.github.com/repos/shanselman/gputaskman/tarball} \\
zsv\_dec2026\_x86\_64.elf & Post-2026 & Locally compiled x86-64 Linux ELF binary built Dec 8, 2026 from \url{https://github.com/liquidaty/zsv/archive/refs/heads/main.tar.gz} \\
arxiv\_2612\_07950.tar & Post-2026 & Dec 2026 arXiv LaTeX source bundle (gunzipped tar): \url{https://arxiv.org/e-print/2612.07950v1} \\
arxiv\_prose\_2026.txt & Post-2026 & Plain English prose extracted (stripping TeX markup/math) from six Dec 2026 arXiv papers: \texttt{2612.\{07984, 07943, 07929, 07896, 07850, 07800\}v1} (\url{https://arxiv.org/e-print/2612.07984v1}, etc.). \\
arxiv\_2612\_12346\_2026.pdf & Post-2026 & Dec 2026 cs.LG arXiv PDF captured Dec 9, 2026: \url{https://arxiv.org/pdf/2612.12346v1.pdf} \\
simple\_keyboard\_2026\_12.apk & Post-2026 & Dec 6, 2026 Android release APK captured Dec 9, 2026: \url{https://github.com/rkkr/simple-keyboard/releases/download/150/app-release.apk} \\
\midrule
random\_control\_256k.bin & Control & 262{,}144 bytes generated locally with Python \texttt{hashlib.shake\_256}. \\
\end{longtable}
\normalsize

\newpage
\begin{table}[H]
\centering
\caption{Exact byte sizes and SHA-256 checksums for all 50 benchmark input files.}
\label{tab:sha256}
\fontsize{6.6}{7.8}\selectfont
\renewcommand{\arraystretch}{1.0}
\setlength{\aboverulesep}{1.5pt}
\setlength{\belowrulesep}{1.5pt}
\setlength{\tabcolsep}{4.0pt}
\rowcolors{2}{black!3}{white}
\begin{tabular}{lrl}
\toprule
\rowcolor{white}File & Size (B) & SHA-256 \\
\midrule
\texttt{grammar.lsp} & 3,721 & \texttt{1b0805dfc0ae706b35aac2bb4e15f02485efd24dda5dbd29de7b2f84d1a88c15} \\
\texttt{xargs.1} & 4,227 & \texttt{c58aeb5d2d1e12751d47e7412b45784405fc30a5671b03d480fa05776e183619} \\
\texttt{fields.c} & 11,150 & \texttt{85d73e354cc50cec76cb5a50537cf8dc035f8cbb8480f9e1cbe2f7d6c23393c7} \\
\texttt{cp.html} & 24,603 & \texttt{e0cd21cef5b6c4069461e949be100080c3ce887de6f1dd8626c480528efaaf61} \\
\texttt{sum} & 38,240 & \texttt{ee5733cd76ecc2f9d8ff156adc3c02a7a851051dcf43a2d56ff4ee4ff606bdb3} \\
\texttt{asyoulik.txt} & 125,179 & \texttt{eaa3526fe53859f34ecdf255712f9ecf0b2c903451d4755b2edaa2e2599cb0fc} \\
\texttt{alice29.txt} & 152,089 & \texttt{7467306ee0feed4971260f3c87421154a05be571d944e9cb021a5713700c38f0} \\
\texttt{lcet10.txt} & 426,754 & \texttt{5314ba1dbb03f471df88bec6cd120a938ef60d0fd3511c5c1dce61bf7463245f} \\
\texttt{plrabn12.txt} & 481,861 & \texttt{07e2e0b461af78c7c647cb53dab39de560198e16f799b4516eccf0fbd69f764c} \\
\texttt{ptt5} & 513,216 & \texttt{0ec3a75089bb52342813496b17e51377bc9eba3cb519a444d67025354841d650} \\
\texttt{kennedy.xls} & 1,029,744 & \texttt{9af47239ca29dfe20e633f80bbbb9a4cc9783d0803d7b2b5626f42e4c3790420} \\
\midrule
\texttt{xml} & 5,345,280 & \texttt{0e82e54e695c1938e4193448022543845b33020c8be6bf3bf3ead2224903e08c} \\
\texttt{ooffice} & 6,152,192 & \texttt{e7ee013880d34dd5208283d0d3d91b07f442e067454276095ded14f322a656eb} \\
\texttt{reymont} & 6,627,202 & \texttt{0eac0114a3dfe6e2ee1f345a0f79d653cb26c3bc9f0ed79238af4933422b7578} \\
\texttt{sao} & 7,251,944 & \texttt{c2d0ea2cc59d4c21b7fe43a71499342a00cbe530a1d5548770e91ecd6214adcc} \\
\texttt{x-ray} & 8,474,240 & \texttt{7de9fce1405dc44ae5e6813ed21cd5751e761bd4265655a005d39b9685d1c9ad} \\
\texttt{mr} & 9,970,564 & \texttt{68637ed52e3e4860174ed2dc0840ac77d5f1a60abbcb13770d5754e3774d53e6} \\
\texttt{osdb} & 10,085,684 & \texttt{60f027179302ca3ad87c58ac90b6be72ec23588aaa7a3b7fe8ecc0f11def3fa3} \\
\texttt{dickens} & 10,192,446 & \texttt{b24c37886142e11d0ee687db6ab06f936207aa7f2ea1fd1d9a36763c7a507e6a} \\
\texttt{samba} & 21,606,400 & \texttt{93ba07bc44d8267789c1d911992f40b089ffa2140b4a160fac11ccae9a40e7b2} \\
\texttt{nci} & 33,553,445 & \texttt{fc63a31770947b8c2062d3b19ca94c00485a232bb91b502021948fee983e1635} \\
\texttt{webster} & 41,458,703 & \texttt{6a68f69b26daf09f9dd84f7470368553194a0b294fcfa80f1604efb11143a383} \\
\texttt{mozilla} & 51,220,480 & \texttt{657fc3764b0c75ac9de9623125705831ebbfbe08fed248df73bc2dc66e2a963b} \\
\midrule
\texttt{geo} & 102,400 & \texttt{913ff6f45610599020c02f543a0d5a1f46cf772412e25a568b683d23db8c447d} \\
\texttt{kodim03.ppm} & 1,179,663 & \texttt{ee3721fc6e0f53b3bcc61bb0b7183962d3f31286619b5739954ab702d90ee5ae} \\
\texttt{E.coli} & 4,638,690 & \texttt{9125dfd87315961ef4286f3856098069e050cc3a2abe65735fe43e69d1996f40} \\
\midrule
\texttt{network\_capture.pcap} & 71,888 & \texttt{18a13521e610587ffeb05a3c4e5ef004c4c1fef0ecd01ae023846492341466d7} \\
\texttt{userdata1.parquet} & 113,629 & \texttt{59d4fdcdd71e5b6ab79d0bc8fae8ee6f144d3639250facb4b519b36b92c8a5cc} \\
\texttt{cesium\_man.glb} & 438,044 & \texttt{b7001eaeea8254bd44773bcd247e78696d94169388fbb2a1800fc69434e777d9} \\
\texttt{librispeech\_speech.wav} & 450,798 & \texttt{faed6f82b889931b090dfc188b7fa9dc93adf00a8fffdf97bc87d76ecb0543d4} \\
\texttt{nasa\_wfpc2.fits} & 699,840 & \texttt{da7c0f1b6643850856cba100e9b3e8db76b80e91583eb088635c416a2b4161b3} \\
\texttt{cmix\_x86\_64.elf} & 874,736 & \texttt{6e49f07d05417fad4342847ef7728904b8c41ecfe34cdc0e2f78c8feaa43badb} \\
\texttt{illumina\_rnaseq.fastq} & 1,000,174 & \texttt{6c6b5d9036478626c6e264642db930ca3f5e1de1d7f672aea7c0c4fcb68a465b} \\
\texttt{chinook.sqlite} & 1,007,616 & \texttt{7651ba378ac2fcd0dfc3c66fb101f7a7eed3ba39a612ec642b96e20702061f15} \\
\texttt{netcdf\_air\_temp.nc} & 7,751,328 & \texttt{c606b89c35970a2983b914b76df4adbb409003ef34aa7cfd7f582e41f307482b} \\
\midrule
\texttt{arxiv\_prose\_2026.txt} & 255,048 & \texttt{55896028d6d009cc00148d94ae4eb5f3a53d3b1fbc3fab5961fb512fb61bd00c} \\
\texttt{simple\_keyboard\_2026\_12.apk} & 629,103 & \texttt{259e9b76be69fb6200342e5d9fdf854cc75a81bf3995c96496849d6ccd15a071} \\
\texttt{arxiv\_2612\_07950.tar} & 706,560 & \texttt{d41b727d2536e4dc307fb87d397c5e83fc5cb40ae2dd461ba724ac6861d2911c} \\
\texttt{osm\_monaco\_2026.pbf} & 710,157 & \texttt{3f5a95a976756060b6ee41441edacef2b28043e26a1fd5dda8809ea8aba61e3d} \\
\texttt{sdo\_aia\_2026\_12\_07.pgm} & 1,048,593 & \texttt{843fc80486251d12d74f89e37243019a6f4cbb70274f616f5d42e2f9a58cc56d} \\
\texttt{nyc\_green\_2026\_09.parquet} & 1,161,701 & \texttt{9c5d21070c030254c2915bf9bd22a1bb48b7accff4f6c82d048a6822135c1f94} \\
\texttt{github\_events\_2026.jsonl} & 1,163,967 & \texttt{dd590e891d965d9736e210c15bf730e0f0852274031f41559dbda2c71cf11b7b} \\
\texttt{arxiv\_2612\_12346\_2026.pdf} & 1,259,785 & \texttt{a118b00bff459d8ade378a73078802d4867e4e9da4a5832217225c383e8baf62} \\
\texttt{wikimedia\_2026\_12\_08.ppm} & 1,286,760 & \texttt{cdc8f9ffc400599fd720fa329ff1ba12241a77a7acb28dd039493a4ad52a9182} \\
\texttt{github\_code\_2026.tar} & 1,607,680 & \texttt{c727ae60b2252eb4980af521e0ea2506ca4ec7ce376dda8f239054f1fb2cd0c9} \\
\texttt{swpc\_mag\_2026\_12.json} & 1,832,341 & \texttt{29dbe3230d3555926d4be9c578ee99dd7d023dd46aa773d0b4e457e8ebffecd0} \\
\texttt{usgs\_earthquakes\_2026.csv} & 2,012,362 & \texttt{1dfece9d3ac77c9fedd186c23c0948d638d7d42d06f49d43545de4ab21b43631} \\
\texttt{zsv\_dec2026\_x86\_64.elf} & 3,090,096 & \texttt{a485adc9537ef4d3d58f963682da523148c88ee1131d72421b30db1ec0a640e1} \\
\texttt{noaa\_slp\_2026.nc} & 4,060,355 & \texttt{d0d9da5a70bdb92cd1eb324ca9bbc555f5398de8844b957ce5ccf6dbeed75c14} \\
\midrule
\texttt{random\_control\_256k.bin} & 262,144 & \texttt{327537d56d844591920eac5f6c1b58118e098e63953b65d39b326307e9641e17} \\
\bottomrule
\end{tabular}
\end{table}

\end{document}